\documentclass[letterpaper]{article} 
\usepackage{aaai2027}  
\usepackage[hyphens]{url}  
\usepackage{graphicx} 
\usepackage{natbib}  
\usepackage{caption} 
\usepackage{booktabs}
\usepackage{array}
\usepackage{amsmath}
\usepackage{tikz}
\usepackage{soul}
\usetikzlibrary{arrows.meta,positioning}
\newcommand{\ci}[2]{{\tiny\color{black!55}[#1,#2]}}

\title{Validate, Diagnose, Distill: Meaning-First Evaluation of LLM
Text Simplification for Accessible Psychosocial Counselling\thanks{Extended version, with technical appendix, of a paper accepted at AAAI-27.}}

\author{
    Eric Rudolph,
    Philipp Steigerwald,
    Jens Albrecht
}
\affiliations{
    Technische Hochschule N\"urnberg Georg Simon Ohm, Nuremberg, Germany\\
    eric.rudolph@th-nuernberg.de
}

\nocopyright
\begin{document}

\maketitle

\begin{abstract}
For readers with cognitive or language impairments, text-based
psychosocial counselling is often written in inaccessibly complex
German. Our mobile counselling app therefore translates counsellor
messages into simplified language on demand.
The scenario is critical because a simplification error can distort
therapeutic meaning. We present a three-stage study (validate,
diagnose, distill) of this setting and show that the
simplifications that an LLM judge scores better often lose more
meaning.
\emph{Validate:} against 1{,}465 human ratings, a pairwise LLM judge
prompted with the domain's plain-language rules reaches the
correlation of trained raters and is robust to position bias and
self-preference.
\emph{Diagnose:} a critic--refine loop (the loop) built from this judge wins
its duels. But the criterion favours simplicity over meaning
preservation, and in counselling an omission may remain invisible to
the reader. When we score meaning first, the verdict flips in the
duels that meaning decides: the loop
silently drops or dilutes twice as many of the source's core
messages as a larger
zero-shot model. A blind human study confirms the reversal.
\emph{Distill:} a 3B on-premise student model reaches meaning parity with
its ${\sim}40\times$ larger teacher when distilled from the
meaning-preserving zero-shot outputs rather than from the loop. The
teacher's remaining advantage (65:35) lies entirely in simplicity.
\end{abstract}

\section{Introduction}

\begin{figure*}[t!]
\centering
\includegraphics[width=\textwidth]{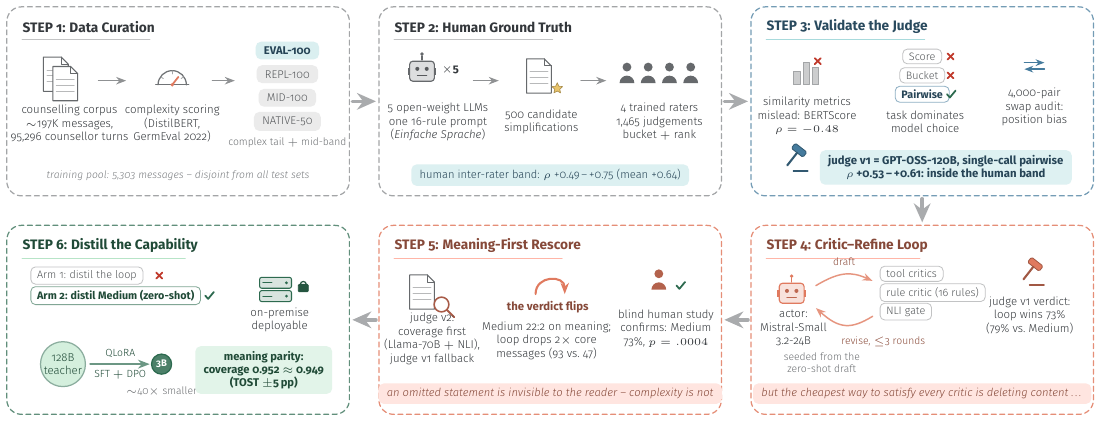}
\caption{The study pipeline.
Counsellor messages are complexity-ranked into the test sets (1);
five open-weight LLMs produce 500 candidates, rated by four trained
raters (2).
\emph{Validate:} a metric screen, a pointwise/pairwise comparison
and a swap
audit yield judge~v1, inside the human inter-rater band (3).
\emph{Diagnose:} the loop wins its duel against Medium, the more
explanatory 128B zero-shot teacher, under judge~v1 (4); judge v2's
meaning stage and
a blind human study flip that verdict (5).
\emph{Distill:} the meaning-preserving teacher yields a 3B
on-premise student model at meaning parity (6).
\label{fig:overview}}
\end{figure*}

Text-based counselling is an established format of psychosocial
care~\citep{Kuehne2009,Dowling2013}. Its complex language,
however, excludes readers with cognitive or language
impairments~\citep{Maass2020}. In Germany alone, 6.2 million adults
(12.1\%) are low-literate~\citep{Grotlueschen2020}, a group with
elevated need for support~\citep{Cooper2007}.
\begin{figure}[!t]
\footnotesize
\definecolor{exlost}{RGB}{178,34,34}%
\definecolor{exkept}{RGB}{0,110,80}%
\newcommand{\exsep}{ \textcolor{black!40}{/} }%
\newcommand{\exbox}[3]{
\begin{tikzpicture}
\node[draw=#1!45,fill=#1!4,rounded corners=2.5pt,line width=0.5pt,
inner sep=5pt,
text width=\dimexpr\linewidth-10pt-1pt\relax]
{{\bfseries\color{#1!85!black}#2}\\[1.5pt]#3};
\end{tikzpicture}}%
\exbox{black}{Counsellor message}{%
[\dots] find ways to calm yourself when you have been startled or
frightened, \ul{without judging yourself}. Since \ul{your usual
coping mechanisms, such as reading a book, are not applicable in
some situations}, try to breathe deeply [\dots]}\\[2.5pt]
\exbox{exlost}{(a) Complex simplification pipeline}{%
[\dots] You can calm yourself.\exsep
\textcolor{exlost}{You must not shout at yourself.}\exsep
\textcolor{exlost}{Sometimes you cannot read.}\exsep
Then take a deep breath. [\dots]}\\[2.5pt]
\exbox{exkept}{(b) Meaning-first pipeline}{%
[\dots] How to calm yourself.\exsep When you are afraid.\exsep
\textcolor{exkept}{Without feeling bad about yourself.}\exsep
\textcolor{exkept}{Sometimes your usual things do not help.\exsep
For example, reading a book.}\exsep
Then you can do this:\exsep Breathe deeply. [\dots]}
\caption{A form-focused judge prefers~(a) in 3/3 duels.
Underlining marks the two source statements at risk: (a) distorts
both (red), (b) preserves both (green).
\label{fig:intro-example}}
\end{figure}
Our target application, a mobile counselling app developed with
counselling practice partners,
translates counsellor messages into simplified language (cf.\
 German Plain Language, DIN ISO~24495-1)
on demand, inside the live chat. The counsellor's original always
remains available.
On our data, LLM simplification fails in three recurring ways: technical
terms remain, statements are silently dropped or diluted, and
statements are invented.
Figure~\ref{fig:intro-example} shows two diluted statements in one
single message (red).
The setting also differs from common practice in two ways.
Evaluation is \emph{reference-free}: no gold simplifications exist.
Deployment is \emph{privacy-constrained}: on-premise or EU-hosted
open weights only.
Figure~\ref{fig:overview} previews the pipeline.

We make three contributions, one per stage.
\emph{Validate}: we validate an LLM judge for German plain-language
simplification against 1{,}465 human ratings, to our knowledge for
the first time.
The judge lies inside the human inter-rater band and passes a
4{,}000-pair positional audit and controls for nondeterminism and
self-preference.
\emph{Diagnose}: we show that a validated judge can still prefer the
output that loses more meaning.
The reason is the criterion that the judge and the raters share: 15
of its 16 rules prescribe simplicity.
The system that this judge prefers drops or dilutes twice as many
core messages as a larger zero-shot model, and the judges vote down
all 12 expert reference translations.
We therefore add a protocol that scores meaning first.
Under this protocol, and in a blind human study, the larger model
wins.
\emph{Distill}: we show that a student preserves as much meaning as
its teacher does.
Trained on the outputs of the meaning-preserving teacher rather than
on the outputs of the critic--refine loop, a 3B on-premise student
reaches meaning parity with its ${\sim}40\times$ larger teacher.
Code, prompts, and rater judgements are in our repository.\footnote{\url{https://github.com/th-nuernberg/meaning-first-simplification}}
Throughout the paper we use canonical names, which
Table~\ref{tab:cast} defines.

\section{Related Work}

\paragraph{LLM-as-judge and its biases.}
LLM-as-judge was popularised by MT-Bench and Chatbot
Arena~\citep{Zheng2023}.
Position bias was identified early~\citep{Wang2023}; its strength
varies with judge and task~\citep{Shi2025}.
Further biases include length and
self-preference~\citep{Gu2024Survey}.
Pairwise protocols align better with human judgement, but are also
easier to attack~\citep{Tripathi2025}.
Rubric-prompted scoring (G-Eval;~\citealp{LiuGEval2023}) likewise
puts the criterion in the prompt.
However, it scores each output in isolation.
On our data, this pointwise task is uncorrelated with human
judgement.
Human-grounded meta-evaluations exist for English general-purpose
tasks~\citep{Chiang2023,Bavaresco2025}.
They consistently find that agreement is task-dependent: judges must be
re-validated per domain.
We contribute this validation for German plain-language counselling
simplification.
We also identify a failure mode that this bias literature does
not cover.
Those biases are deviations of the judge from its criterion.
Our judge is faithful.
The blind spot lies in the criterion: it weights simplicity
over meaning preservation.
No judge-side debiasing addresses this. The missing dimension
needs explicit scoring.

\paragraph{Critique and refinement.}
In iterative self-correction, a model drafts, receives critique, and
revises.
Self-Refine~\citep{Madaan2023} lets the model critique its own
output, CRITIC~\citep{Gou2024} grounds critique in external tools,
and DeCRIM~\citep{Ferraz2024} decomposes instructions into single
constraints that are critiqued individually. Our loop follows this
rule-wise pattern.
These frameworks share two assumptions.
The critics are assumed to be trustworthy. Whether their feedback
tracks human judgement is not tested.
And gains are measured between independently sampled generations,
conflating the revision effect with sampling noise.
We add three safeguards: critics are selected and calibrated on our
own human validation.
The loop revises the same fixed draft (\emph{seeded}), so duels
isolate the revision effect.
And the cheapest way to satisfy all critics at once is to delete
or dilute content: this improves every readability signal, reduces
rule violations, and passes an entailment check.
A separate meaning-first protocol measures this shortcut.

\paragraph{German simplification and its evaluation.}
Plain Language (\textit{Einfache Sprache}; DIN ISO~24495-1) and
Easy Language (\textit{Leichte Sprache}; DIN SPEC~33429) are
distinct, standardised German registers~\citep{Bredel2016}.
Corpora and systems concentrate on news and administrative
text~\citep{Toborek2023,Anschuetz2025}; high-stakes simplification
has been studied for English medical texts~\citep{Devaraj2021}, and
we are not aware of counselling simplification data in any
language.
Classic metrics are insensitive to central simplification
qualities~\citep{AlvaManchego2021}.
DETECT~\citep{Korobeynikova2025} validates a learned metric and an
LLM judge against expert ratings of German news sentences, with one
score per dimension.
FineSurE~\citep{Song2024} matches key facts in summaries and reports
completeness as a separate dimension.
With separate dimensions, a simpler text can make up for lost
meaning.
We show that a judge can agree with human ratings and still prefer
the output that loses more meaning.

\paragraph{Accessible communication and its users.}
Easy Language research treats comprehensibility as an empirical,
user-tested property~\citep{Fajardo2014,Maass2020}, and reviews find
little evidence that Easy-Read documents help their
readers~\citep{Sutherland2016,Chinn2017}.
Critics and judges can enforce a standard.
Only target-group studies can show that it helps its readers.

\paragraph{Distilling refinement into deployable models.}
Constitutional AI revises outputs against explicit principles and
distils the revisions back into the model~\citep{Bai2022}. Small
task-specific students are the standard route to deployment under compute and
privacy constraints~\citep{Hsieh2023,Anschuetz2025}.
We instantiate the pattern under privacy constraints and contrast
two supervision signals: the loop's outputs versus a capable
teacher's zero-shot outputs.

\section{Method}

Figure~\ref{fig:overview} illustrates the pipeline end to end,
colour-coded to the four subsections that follow.

\subsection{Data and Human Ground Truth (steps 1--2)}

\begin{table}[t]
\centering
\footnotesize
\setlength{\tabcolsep}{4pt}
\begin{tabular}{@{}p{0.48\columnwidth}p{0.48\columnwidth}@{}}
\toprule
\multicolumn{2}{@{}l@{}}{\emph{Instruments.}}\\
\textbf{judge v1}: validated pairwise judge (GPT-OSS-120B), 16-rule prompt. & \textbf{judge v2}: meaning-first, coverage first (Llama-70B{+}NLI), judge v1 fallback.\\
\addlinespace[1pt]
\multicolumn{2}{@{}l@{}}{\emph{Test sets}}\\
\textbf{EVAL-100}: 100 most complex messages, primary test set. & \textbf{REPL-100}: ranks 101--200, never trained/calibrated; replication set.\\
\textbf{NATIVE-50}: 50 native German messages below the training threshold. & \\
\addlinespace[1pt]
\multicolumn{2}{@{}l@{}}{\emph{Systems}}\\
\textbf{the loop}: critic--refine loop, Mistral-Small-3.2-24B. & \textbf{rewrite control}: one revision pass, same actor.\\
\textbf{Medium}: Mistral-Medium-3.5-128B, zero-shot teacher. & \textbf{students}: Arm 1 (loop), Arm 2 (Ministral-3-3B).\\
\bottomrule
\end{tabular}
\caption{Canonical names used throughout.}
\label{tab:cast}
\end{table}

\paragraph{Source corpus.}
Our source texts combine the public counselling and emotional-support datasets
ESConv~\citep{Liu2021}, Anno-MI~\citep{Wu2022},
HOPE~\citep{Malhotra2022}, CounselChat~\citep{Bertagnolli2020},
EmpatheticDialogues~\citep{Rashkin2019}         and Psych8k~\citep{Liu2023},
machine-translated into German, with project-internal, natively
German data (simulated mail counselling and chatbot dialogues).
After harmonisation the corpus holds ${\sim}197$K messages, of which
95{,}296 are counsellor turns.
We score all counsellor turns with a DistilBERT complexity model
trained on the GermEval~2022 text-complexity shared
task~\citep{Mohtaj2022,Anschuetz2022}; on its 1--7 MOS scale,
11{,}271 messages score ${\geq}3.0$ and 5{,}503 ${\geq}4.0$.

\paragraph{Benchmark and splits.}
The 100 most complex messages (scores $5.05$–$5.34$; mean length 688
characters) form the evaluation benchmark EVAL-100.
We sample the top of the complexity ranking rather than stratifying
across complexity bands: the most complex messages are where
simplification is requested.
All 100 stem from the translated public sources (82\% Psych8k, 18\%
CounselChat).
NATIVE-50 is the check against translation artefacts.
Ranks 101–200 form REPL-100, a replication set excluded from
training. The 5{,}303 messages with scores ${\geq}4.0$ that belong
to neither set form the training pool ($5{,}503 - 200$).
EVAL-100 is never used for training. Its one calibration overlap is
disclosed below.
NATIVE-50 holds 50 natively German counsellor messages from
simulated chat counselling (complexity $3.77$–$3.99$, just below the
training threshold, never trained on).
The more complex native messages belong to the training pool.

\paragraph{Simplifications and annotation.}
Each EVAL-100 text was simplified by five open-weight LLMs
(Mistral-Small-3.2-24B, Magistral-Small, Llama-3.3-70B,
Llama-3.1-405B, Llama-3.1-8B) under one 16-rule German plain-language prompt, yielding 500 candidates.
Four student raters annotated the candidates with a two-stage scheme
(quality bucket Gut/Mittel/Schlecht, then rank within bucket).
This yielded 1{,}465 judgements, with every candidate rated by
at least one rater.
A fifth rater used the quality buckets very differently and is
excluded.
With this rater $\alpha$ is lower and the judge result holds
(appendix).
Per-candidate quality is a rank-within-bucket score averaged over
raters (formula in the appendix).
Krippendorff's $\alpha$~\citep{Krippendorff2018} (ordinal, all four raters) is
$0.51$, i.e.\ moderate agreement.
A leave-one-rater-out analysis gives the reference band that any
automatic evaluator should be measured against: each rater's
per-item correlation with the mean of the remaining raters ranges
from $\rho={+}0.49$ to ${+}0.75$ (mean ${+}0.64$).
Both the annotation criteria and all judge prompts are grounded in
the same 16-rule criterion, so the evaluation measures adherence
to this criterion rather than rater preference.

\subsection{Validate (step 3)}

Which automatic signals (metrics or LLM judges) can stand in for
human judgement, and under which protocol?

\paragraph{Automatic metrics.}
For every candidate we compute simplicity-oriented signals (Wiener
Sachtextformel~\citep{Bamberger1984} and DistilBERT complexity
reduction, sentence statistics) and similarity-oriented signals
(BERTScore~\citep{Zhang2020}, semantic cosine to the source).
Each signal is correlated with mean human quality (per-item Spearman
$\rho$ averaged over items).

\paragraph{Pointwise vs.\ pairwise judging.}
We compare three judgement tasks on a 20-item subset, all with the
same 16-rule criterion in the prompt, across five open-weight judges
(three generators plus GPT-OSS-120B and Mistral-Small-4-119B, which
generated none).
Two are pointwise, rating each candidate on its own:
\textit{Score} (1--10; absolute overall quality) and \textit{Bucket} (the raters'
Gut/Mittel/Schlecht scheme).
The third task is comparative: \textit{Pairwise} compares an item's
candidates in every possible pairing.
From this comparison, we take the strongest task--judge combination
and scale it to all 100 items, with a bootstrap CI on its per-item
correlation with the human ratings.
To guard against selection bias, we re-report it on the 80 items
that this selection did not use.

\paragraph{Position-bias audit.}
Each available judge receives 1{,}000 pairs (100 items $\times$ 10
pairs) in both presentation orders at temperature~0.
On disagreement, up to three further forward+reversed rounds
follow. The majority decides, and still-tied pairs count as
\emph{deadlock}.
We report flips under swapping, first-position share, deadlock
share, and naive vs.\ swap-debiased correlation.

\subsection{Diagnose (steps 4--5)}

\begin{figure}[t]
\centering
\definecolor{cJv1}{HTML}{C98500}%
\definecolor{cJv2}{HTML}{4A3AA7}%
\definecolor{cInk}{HTML}{33373B}%
\tikzset{
  pics/gavel/.style={code={\colorlet{picc}{#1}%
    \begin{scope}[rotate=-38]
      \draw[fill=picc, draw=picc!70!black, line width=0.25pt, rounded corners=0.3pt]
        (-0.05,0.04) rectangle (0.05,0.085);
      \draw[picc!70!black, line width=0.4pt, line cap=round] (0,0.04) -- (0,-0.07);
    \end{scope}
    \draw[picc!70!black, line width=0.4pt, line cap=round] (0.0,-0.10) -- (0.10,-0.10);
  }},
  pics/gauge/.style={code={\colorlet{picc}{#1}%
    \fill[picc] (-0.085,-0.05) rectangle (-0.035,0.015);
    \fill[picc] (-0.025,-0.05) rectangle (0.025,0.10);
    \fill[picc] (0.035,-0.05) rectangle (0.085,-0.005);
    \draw[picc, line width=0.4pt] (-0.10,-0.062) -- (0.10,-0.062);
  }},
  pics/loupe/.style={code={\colorlet{picc}{#1}%
    \draw[picc, line width=0.4pt] (0,0) circle (0.06);
    \draw[picc, line width=0.5pt, line cap=round] (0.043,-0.043) -- (0.10,-0.10);
  }},
  pics/shield/.style={code={\colorlet{picc}{#1}%
    \draw[fill=picc!14, draw=picc, line width=0.5pt, line join=round]
      (-0.075,0.09) -- (0.075,0.09) -- (0.075,-0.025)
      .. controls (0.075,-0.09) and (0.038,-0.115) .. (0,-0.135)
      .. controls (-0.038,-0.115) and (-0.075,-0.09) .. (-0.075,-0.025) -- cycle;
    \draw[picc, line width=0.5pt, line cap=round, line join=round]
      (-0.032,0.015) -- (-0.008,-0.018) -- (0.04,0.048);
  }},
  pics/robot/.style={code={\colorlet{picc}{#1}%
    \draw[picc, line width=0.3pt] (0,0.10) -- (0,0.135);
    \draw[fill=picc!15, draw=picc, line width=0.32pt, rounded corners=0.5pt]
      (-0.085,0.10) rectangle (0.085,-0.045);
    \fill[picc] (-0.035,0.05) circle (0.017) (0.035,0.05) circle (0.017);
    \draw[picc, line width=0.3pt, line cap=round] (-0.035,-0.005) -- (0.035,-0.005);
  }},
  pics/trophy/.style={code={\colorlet{picc}{#1}%
    \fill[picc]
      ([shift=(90:0.105)]0,0.012) -- ([shift=(126:0.038)]0,0.012)
      -- ([shift=(162:0.105)]0,0.012) -- ([shift=(198:0.038)]0,0.012)
      -- ([shift=(234:0.105)]0,0.012) -- ([shift=(270:0.038)]0,0.012)
      -- ([shift=(306:0.105)]0,0.012) -- ([shift=(342:0.038)]0,0.012)
      -- ([shift=(18:0.105)]0,0.012) -- ([shift=(54:0.038)]0,0.012) -- cycle;
  }},
}
\begin{tikzpicture}[
  node distance=1.6mm and 3mm,
  box/.style={draw=cInk!55, rounded corners=1pt, align=center, font=\tiny,
              inner sep=1.8pt, minimum height=4mm},
  crit/.style={box, fill=cInk!6},
  jv1/.style={box, fill=cJv1!10, draw=cJv1!75, text=cInk},
  arr/.style={-{Stealth[length=1.3mm]}, thin, draw=cInk!70},
  lab/.style={font=\tiny, align=left, text=cInk},
  panel/.style={font=\tiny\itshape, align=center, text=cInk!85}
]
\node[panel] (pa) {(a) Generation: critic--refine loop};
\node[box, below=1.2mm of pa, minimum width=36mm] (actor)
  {\textbf{Actor} (Mistral-Small-3.2)\\draft $d_0$ / revision $d_{k+1}$};
\node[crit, below=of actor, minimum width=36mm] (tool)
  {\textbf{T\,·\,Tool critics} \emph{(local)}\\
   WS, complexity, sentence stats};
\node[jv1, below=of tool, minimum width=36mm] (rule)
  {\textbf{R\,·\,Rule critic} \emph{(judge v1)}\\
   16 DIN rules $\to$ span, fix hint};
\node[crit, below=of rule, minimum width=36mm] (nli)
  {\textbf{F\,·\,Faithfulness gate} \emph{(NLI)}\\
   sentence-wise entailment};
\node[box, below=of nli, minimum width=36mm, fill=cInk!12] (sel)
  {\textbf{Best-of-trajectory}\\
   violations $\to$ faith.\ $\to$ earliest};
\draw[arr] (actor) -- (tool);
\draw[arr] (tool) -- (rule);
\draw[arr] (rule) -- (nli);
\draw[arr] (nli) -- (sel);
\draw[arr] (nli.west) -- ++(-1.8mm,0) |-
  node[lab, pos=0.25, left=0pt, align=right] {$\le$3\\rounds}
  (actor.west);
\node[panel] (pb) at ([xshift=38.5mm]pa.center)
  {(b) Measurement: judge v2};
\node[box, below=1.2mm of pb, minimum width=35mm,
      fill=cJv2!8, draw=cJv2!70] (s1)
  {\textbf{Stage 1\,·\,Meaning} \emph{(70B+NLI)}\\
   core messages: contained /\\weakened / missing\\
   pres.\ $=$ coverage $-\,0.1$/hall.\\
   $|\Delta| > \text{margin} \Rightarrow$ meaning decides\\
   \emph{measures omissions the gate passes}};
\node[jv1, below=of s1, minimum width=35mm] (s2)
  {\textbf{Stage 2\,·\,Simplicity} \emph{(fallback)}\\
   3-pass majority};
\draw[arr] (s1) -- node[lab, right=1pt] {else} (s2);
\draw[arr] (sel.east) -- ++(1.5mm,0) |-
  node[lab, pos=0.45, rotate=90, anchor=center, fill=white,
       inner sep=0.6pt] {duels} (s1.west);
\node[below=1.6mm of s2, minimum width=35mm, align=center,
      font=\tiny, text=cJv1!60!black, draw=cJv1!45, fill=cJv1!5,
      rounded corners=1pt, inner sep=1.8pt, dash pattern=on 1.2pt off 1pt]
  (note) {one model, two roles:\\\textbf{R} in (a) $=$ \textbf{Stage 2} in (b)};
\pic[scale=1.45] at ([xshift=2.5mm]actor.west) {robot=cInk!75};
\pic[scale=1.45] at ([xshift=2.5mm]tool.west) {gauge=cInk!75};
\pic[scale=1.45] at ([xshift=2.5mm]rule.west) {gavel=cJv1};
\pic[scale=1.45] at ([xshift=2.5mm]nli.west) {shield=cInk!75};
\pic[scale=1.45] at ([xshift=2.5mm]sel.west) {trophy=cInk!75};
\pic[scale=1.45] at ([xshift=2.5mm,yshift=-2.6mm]s1.north west) {loupe=cJv2};
\pic[scale=1.45] at ([xshift=2.5mm]s2.west) {gavel=cJv1};
\pic[scale=1.45] at ([xshift=2.5mm]note.west) {gavel=cJv1};
\end{tikzpicture}
\caption{The mechanics behind steps~4 and~5 of
Figure~\ref{fig:overview}. Amber marks judge v1, which the loop
consults as its rule critic and judge v2 falls back on.}
\label{fig:instruments}
\end{figure}
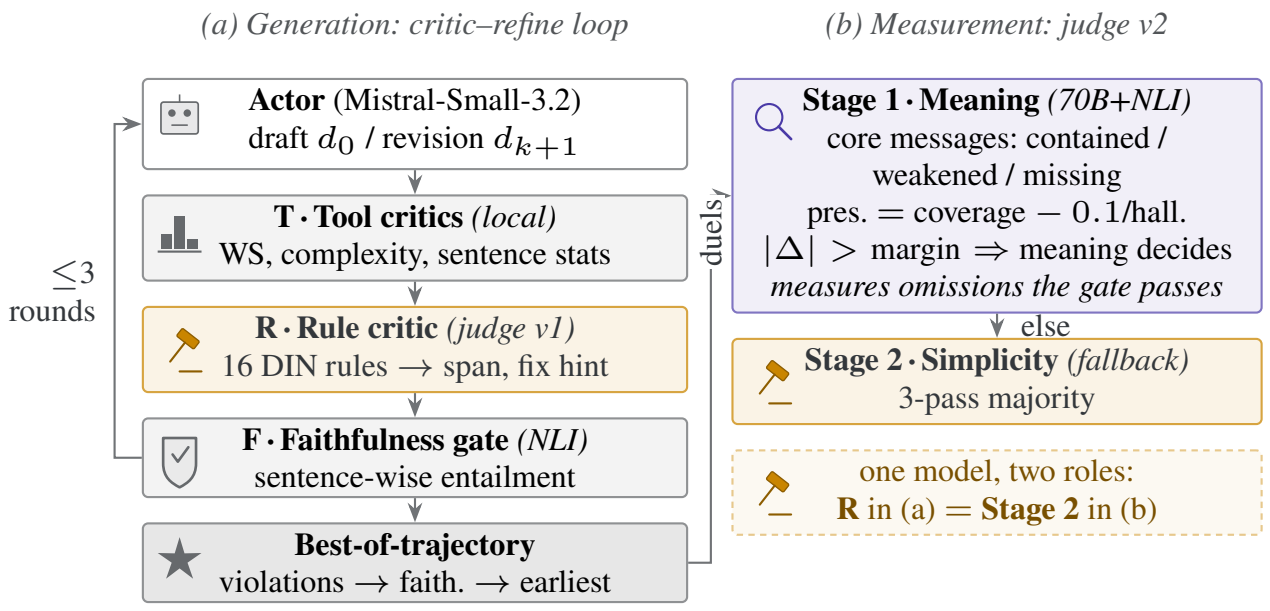

Does the critic--refine loop built from the validated judge improve
its drafts, and what does the shared criterion reward?

\paragraph{The critic--refine loop.}
The loop works as follows (Figure~\ref{fig:instruments}a): the
actor Mistral-Small-3.2-24B drafts, and three critics review the
draft.
Deterministic \emph{tool critics} re-measure it with the simplicity
signals that the validation identifies as most human-aligned (Wiener
Sachtextformel, complexity model, sentence statistics) and flag
every signal for which the draft misses the calibrated threshold.
A \emph{rule critic}, the loop's only LLM critic (the judge-v1
model; Table~\ref{tab:cast}), checks the 16 rules individually and
returns the offending span with a fix hint.
A \emph{faithfulness gate} splits the draft into sentences and asks
a local NLI model whether the source supports each one.
The faithfulness score is the fraction of supported sentences. A
revision below a calibrated threshold is blocked.
The actor revises against this bundled feedback for at most three
rounds.
The problem is that the gate asks whether every sentence in the
draft is supported by the source (\emph{entailment precision}),
never whether the draft still covers everything that the source
said.
Dropping or diluting content therefore costs nothing, and
deleting sentences can even raise the score.
This deletion-or-dilution shortcut optimises every readability
metric.
The meaning-first protocol below measures it, but nothing in the
loop blocks it.
All thresholds are calibrated on the human ratings, and faithfulness
degrades across revision rounds (both in the appendix).
The loop therefore returns not the final draft but the revision round
with the fewest open violations (ties are broken by faithfulness,
then by the earlier round).

\paragraph{Duel protocol.}
Every condition comparison is a duel: judge v1 sees two candidates in
randomised order and must pick one (bootstrap CIs over items).
Because the judge flips 21/100 verdicts between repeated runs on
identical input, even at temperature~0, each duel is judged in three
independent passes and decided by per-item majority.
In \emph{seeded} duels the pair is a draft and its own revision.
The loop revises the finished zero-shot draft instead of writing its
own, so the comparison isolates what critique adds.
Where the loop does not revise a draft, the pair is identical and
the verdict is a coin flip.
We therefore report seeded duels over the 52 of 100 drafts that the
loop revised.

\paragraph{Diagnosing the criterion.}
Judge v1 faithfully applies the criterion in its prompt, which makes
the criterion itself decisive: 15 of its 16 rules prescribe
simplicity (word choice, sentence shape), while meaning
preservation appears in the prompt only as a trailing instruction.
A first indication comes from an easy-language expert.
Her reference translations are consistently longer and more
explanatory, yet the judges vote down all 12 (below).
Three probes measure what the criterion actually weights.
\emph{Self-justifications}: on duels that all three passes decide
alike,
the judge explains its verdict, and we count which rules it cites.
\emph{Dose–response}: does the shorter-sentence candidate win more
often as the length gap widens?
\emph{Layout ablation}: re-judging the same text with line breaks
versus flowing paragraphs shows how much presentation alone can
contribute.
Judge and human raters share the criterion, so what the probes
reveal applies to both.

\paragraph{The meaning-first protocol (judge v2).}
Therefore we put a meaning stage in front of judge v1. The result,
judge v2, scores meaning first and falls back to judge v1 only when
meaning is tied (Figure~\ref{fig:instruments}b).
The ordering reflects which failure a reader can recover from, not
a general primacy of meaning: an overly complex text fails visibly,
and the reader can re-read, ask, or open the original.
A dropped statement leaves no such trace, so an omitted caveat or
crisis instruction can do more harm than residual complexity.
\emph{Stage~1} extracts the source's core messages and confirms each
against the candidate with a three-way verdict (contained / weakened
/ missing).
Extractor and confirmer are Llama-3.3-70B, a different model from
judge v1, chosen to avoid circularity. A sentence counts as a
hallucination only when both the NLI screen and a following LLM
check find it unsupported by the source.
Coverage is the share of the source's core messages that the
candidate keeps. The preservation score is this coverage minus $0.1$ for each
hallucination flag.
If the two candidates' preservation scores differ by more than the
margin (default $0.10$, so that neither a single hallucination flag
nor a single weakened message can decide a duel), the duel is
decided on meaning alone.
Otherwise \emph{Stage~2} falls back to judge v1 under the three-pass
majority protocol.

\subsection{Distill (step 6)}

The distillation stage contrasts two supervision signals: Arm~1
trains on the loop's outputs, Arm~2 on a capable teacher's zero-shot
outputs.

\paragraph{Arm 1: distilling the loop.}
Running the loop over the 5{,}303-message training pool yields
5{,}303 SFT pairs (source $\to$ the loop's final draft).
We train Qwen3-4B-Instruct with QLoRA~\citep{Dettmers2023}
(hyperparameters in the appendix); a DPO~\citep{Rafailov2023}
variant on judge-verified preference pairs is reported there.
Two ablation baselines isolate what distillation learns: the untuned
student under the same prompt, and an identically trained SFT
student whose targets are the unrefined first drafts.
All Arm-1 duels use judge v1 under the three-pass majority protocol.

\paragraph{Arm 2: distilling the capability.}
Arm~2 distils the teacher signal directly.
Its SFT targets are 5{,}303 zero-shot simplifications from Medium
(Mistral-Medium-3.5-128B; Table~\ref{tab:cast}) over the same
training pool, layout-normalised to flowing paragraphs.
DPO pairs contrast the Medium target (chosen) with the production
model's first draft (rejected).
We use no judge verification here.
Judge v1's measured brevity bias would filter out
meaning-preserving targets.
And letting the teacher verify its own outputs would reintroduce
the self-preference risk that the validation excludes by
construction.
We train four students with identical QLoRA settings (Qwen3-4B as in
Arm~1, plus Qwen3.5-0.8B, Qwen3.5-2B and Ministral-3-3B).
A guard removes reasoning traces that small students sometimes emit
even when instructed not to.
Arm-2 duels are judged with judge v2, whose simplicity stage applies
the same three-pass majority rule.

\section{Results}

\begin{table}[t]
\centering
\footnotesize
\setlength{\tabcolsep}{3pt}
\begin{tabular}{@{}>{\raggedright\arraybackslash}p{0.435\columnwidth}@{}
                r@{}l@{\hspace{5pt}} c c@{}}
\toprule
 & \multicolumn{2}{c}{\textbf{v1}} & \textbf{v2-m} & \textbf{HU} \\
\midrule
\multicolumn{5}{@{}l}{\emph{Shared writing style (all Mistral-Small-3.2)}}\\
loop vs.\ zero-shot, seeded & \textbf{38}:14\, & \ci{62}{85} & 3:6 & 48:33 \\
rewrite ctrl.\ vs.\ zero-shot & \textbf{77}:23\, & \ci{68}{85} & --- & --- \\
loop vs.\ rewrite control & 42:58\, & \ci{33}{52} & 8:8 & 48:41 \\
\addlinespace[2pt]
\multicolumn{5}{@{}l}{\emph{Styles differ}}\\
loop vs.\ Medium & \textbf{79}:21\, & \ci{71}{87} & 2:\textbf{22} & 16:\textbf{44} \\
\addlinespace[2pt]
\multicolumn{5}{@{}l}{\emph{Distillation}}\\
SFT student vs.\ untuned & \textbf{75}:25\, & \ci{66}{83} & --- & --- \\
SFT student vs.\ 24B teacher & 42:58\, & \ci{33}{52} & 19:21 & --- \\
Ministral-3B vs.\ Medium & \multicolumn{2}{c}{---} & 9:9 & 34:\textbf{55} \\
Qwen3.5-2B vs.\ Medium & \multicolumn{2}{c}{---} & 4:\textbf{44} & --- \\
\bottomrule
\end{tabular}
\caption{Main results on EVAL-100: wins:losses over \emph{decided}
duels, first-named system first.
\textbf{Bold}: winner whose 95\% interval excludes 50.
Brackets: bootstrap CIs on the v1 share ($n{=}100$; seeded row: the
52 revised drafts).
v2-m: judge-v2 meaning stage, margin $0.10$; HU: blind human
studies.
Splits, margin sweep, and further breakdowns: appendix; names:
Table~\ref{tab:cast}.}
\label{tab:main}
\end{table}

\subsection{Validate (step 3)}

\paragraph{Automatic metrics.}
Simplicity-oriented signals align with humans (Wiener Sachtextformel
reduction $\rho={+}0.65$, model-based complexity reduction
$\rho={+}0.64$).
Similarity-oriented signals do not: BERTScore recall
$\rho=\mathbf{-0.48}$, semantic cosine ${\approx}0$.
A good simplification must depart from its source, so
source-similarity rewards conservative outputs.
Similarity therefore does not belong in a single quality score.

\paragraph{Comparative judging beats absolute scoring.}
Both pointwise tasks are uncorrelated with human judgement for
every judge. Pairwise win-rates align.
Scaled to all 100 items, single-call pairwise evaluation with
GPT-OSS-120B achieves $\rho={+}0.529$, bootstrap 95\% CI
$[{+}0.45,{+}0.61]$ (per-item Spearman $\rho$ vs.\ the rater
aggregate; 10k-resample bootstrap).
On the 80 items not used for task and judge selection the estimate
is essentially unchanged, so the selection overlap inflates the
reported correlation by at most $0.01$ (appendix).
This places the judge within the leave-one-rater-out range of the
four human raters (${+}0.49$–${+}0.75$, mean ${+}0.64$), comparable
to a single trained rater.

\begin{table}[t]
\centering
\small
\setlength{\tabcolsep}{3pt}
\begin{tabular}{lrrrrr}
\toprule
\textbf{Judge} & \textbf{Bias} & \textbf{Pos-1} & \textbf{Dead-} & $\rho_\text{naive}$ & $\rho_\text{deb.}$ \\
 & & & \textbf{lock} & & \\
\midrule
Mistral-Small-3.2 & 55.9\% & 90.3\% & 55.0\% & ${+}0.43$ & ${+}0.47$ \\
Magistral-Small$^{\dagger}$ & 56.6\% & 90.8\% & 55.2\% & ${+}0.37$ & ${+}0.41$ \\
Llama-3.3-70B & 51.4\% & 86.9\% & 50.8\% & ${+}0.30$ & ${+}0.34$ \\
GPT-OSS-120B & \textbf{20.5\%} & \textbf{62.2\%} & \textbf{3.5\%} & $\mathbf{{+}0.58}$ & $\mathbf{{+}0.61}$ \\
\bottomrule
\end{tabular}
\caption{Swap experiment (1{,}000 pairs per judge, both orders).
Bias = outcome flips under swapping; Pos-1 = first-position share;
deadlock = unresolved. $^{\dagger}$Reasoning model.}
\label{tab:bias}
\end{table}

\paragraph{Position bias.}
Table~\ref{tab:bias} summarises the swap experiment.
Three judges show extreme first-position preference and, at
temperature~0, leave half of all pairs in deadlock, so
majority-vote debiasing is both expensive and discards many pairs.
GPT-OSS-120B is the sole robust judge.
Debiasing improves the robust judge's correlation by only $0.03$
(${+}0.58\!\to\!{+}0.61$) while doubling the cost, so we
use single-call pairwise judging with randomised presentation order
throughout.
This configuration is \emph{judge~v1} (Table~\ref{tab:cast}).
GPT-OSS-120B was excluded from the candidate-generator
pool to rule out self-preference.

\subsection{Diagnose (steps 4--5)}

Under judge v1 the loop performs well
(Table~\ref{tab:main}): it revises 52 of 100 EVAL drafts.
On the other 48 the output equals the seed: 36 pass all critics
untouched, and on the rest the loop discards its own revisions as
worse.
Among revised items the revision wins 73\% of its duels
(Table~\ref{tab:main}).
The REPL-100 replication gives 64\%. Pooled over EVAL-100
and REPL-100, the win-rate is 68\%.
Open critic findings drop from $3.9$ to $0.5$ while faithfulness
holds steady.

\paragraph{Rewrite control.}
The central ablation is the rewrite control: a Self-Refine-style
baseline that revises every zero-shot draft exactly once under a
generic ``check the 16 rules and improve'' instruction (same actor,
no critics).
It changes 73 of 100 drafts and beats zero-shot 77:23.
In direct duels, the full loop does not beat it
(Table~\ref{tab:main}).
Under judge v1, most of the measurable gain thus comes from a
second revision pass alone, not from the critics' findings.
What the loop's critics add is control: selective revision
(52 vs.\ 73 drafts changed), a per-draft record of passed
thresholds, and an entailment-precision floor that the control
meets only by accident.

\paragraph{Ablations and replication.}
The appendix reports the critic ablations and the NATIVE-50
replication.
Because the judge-v1 model also serves as rule critic, all seeded
duels were re-judged by the three uninvolved judges.
The verdicts are at chance level and dominated by position ties,
so the blind human studies are decisive.

\paragraph{The criterion blind spot, measured.}
(i)~\emph{Self-justifications}: in the eight unanimous duels, the
simplicity rules
dominate every justification, while meaning preservation is cited
in 0/8. The judge even notes the losing text's better preservation
without weighting it.
(ii)~\emph{Dose–response}: the shorter-sentence candidate wins 60\%
of duels where the sentence-length gap is small and 88\% where it is
large.
(iii)~\emph{Layout}: presenting the same text with line breaks
versus flowing paragraphs shifts its win rate by 10pp. The format
effect is therefore present but too small to explain the pattern.
(iv)~\emph{Expert translations}: none of the 12 reference
translations passes the calibrated critic thresholds, and Medium,
the loop and the strongest distilled student all ``beat'' the
expert in the aggregate (9:3, 9:3, 10:2), entirely through the
simplicity stage.
Judge v2's meaning stage instead ranks her first in every pairing;
against the loop she scores coverage $0.986$ vs.\ $0.921$ and takes
all three meaning-decided duels.
The blind spot is a property of the shared criterion, not of
the judge model.

\paragraph{Meaning-first evaluation.}
The rewrite-control result holds under judge v2 where candidates
share one writing style.
The rewrite control still matches or beats the loop (59/100
aggregate, robust across margins; meaning stage 8:8).
Under judge v2, however, only nine of the loop-vs-seed duels are
decided on meaning (3:6). That is too few to support a conclusion.
Where the styles differ, the meaning verdict flips
(Table~\ref{tab:main}).
Judge v1 prefers the loop to Medium.
Under judge v2, the meaning stage decides 24 of the 100 duels, 22
of them for Medium.
The aggregate, in contrast, is margin-sensitive (Medium 61:39 at
$0.05$, loop 62:38 at the operating margin).
The flip is therefore claimed for the meaning dimension, not the
margin-dependent aggregate.
The mechanism is measured directly: of 595
extracted core messages, the loop output loses or weakens twice as
many as Medium (93 vs.\ 47; $p{=}3{\times}10^{-7}$).
Because core messages are grouped within texts, we also compare the
systems text by text (paired Wilcoxon over texts).
The loop loses more on 43 texts, Medium on 5.
Most of this gap exists before the loop revises.
In the seeded comparison, the zero-shot drafts of the 24B actor
already lose 80 of the 595 messages, and the loop's revisions lose
91 (paired over texts, $p{=}.04$).
The gap to Medium thus reflects the smaller actor and the loop
together.
Our claim concerns the criterion: judge v1 prefers the output that
loses more meaning.
The meaning verdict does not depend on the hallucination penalty
(0:16 without it), and it replicates with GPT-OSS-120B as extractor
and confirmer (84 vs.\ 43).
Two human audits check the meaning stage (appendix).
In the first, three trained annotators and one of the authors
re-labelled 208 of its verdicts, blind to the system.
Judge v2 is more lenient than every annotator, so it underestimates
absolute meaning loss for both systems.
The direction holds in all four label sets: Medium keeps more core
messages than the loop (pooled, $p{=}.013$).
Agreement on single verdicts is low (Fleiss' $\kappa{=}0.13$).
In the second audit, three annotators rated 84--94\% of 324
extracted core messages as faithful to the source.
Hallucination flags are comparable (14 vs.\ 10), and both conditions
retain source technical terms at indistinguishable rates (26 vs.\
24 items).
Translation does not explain the difference.
On 88 native messages of complexity 4--5, the loop loses $0.22$ more
core messages per text than Medium ($p{=}.01$).
On 50 translated messages that match NATIVE-50 in complexity, it
loses $0.36$ more ($p{=}.005$).
Across 300 translated texts the difference grows with source
complexity ($\rho{=}{+}0.15$, $p{=}.012$).
On NATIVE-50 itself two runs of the loop disagree (appendix).

\paragraph{The human verdict.}
In a blind study, two raters compared the loop with Medium on a
stratified 30-item subset (controls: appendix).
The raters answered the same rules-first question as judge v1,
including the same trailing meaning instruction, so the study does
not presuppose the meaning-first ordering.
In aggregate, 44 of 60 votes favour the Medium texts
(Table~\ref{tab:main}).
Both raters judged the same texts, so we test by text: on 15 of the
30 texts both raters chose Medium, and on one both chose the loop
(sign test, $p{=}.0005$).
The human verdict thus agrees with judge v2's meaning stage.
It contradicts judge v1, and also the judge-v2 aggregate at its
operating margin.
The verdict is position-robust with Medium in either slot and
consistent across raters in aggregate.
Yet item-level agreement is at chance ($\kappa{=}-0.19$): on
near-indifferent pairs, individual human verdicts flip as readily as
the judge's, and only aggregates show a signal.
One caveat: the interface offered no tie option, so item-level noise
is partly interface-induced.
The blind studies of the loop's two duels within its own style gave
no clear result (Table~\ref{tab:main}; three raters each).
No claim rests on them.

\subsection{Distill (step 6)}

\paragraph{Arm 1: what does distillation learn?}
SFT lifts the 4B student over its untuned self by 75:25
(Table~\ref{tab:main}): task-specific fine-tuning, not scale, closes
most of the gap.
The loop also has a measurable effect: the student trained on
loop-refined targets beats an identically trained student whose
targets are unrefined first drafts.
This advantage holds under judge v1 only.
The meaning stage shows no difference between the two students
(appendix).
The rewrite control
matches the loop in direct duels, yet loop-refined targets are the
better supervision: the output a judge prefers is not always the one
that trains a better student.
The compression question stays open: the SFT student shows no
significant deficit against its $6\times$ larger teacher but fails
the equivalence test (Table~\ref{tab:main}).
Meaning-first, student and teacher are equivalent (TOST $\pm$5pp,
appendix), both near coverage $0.90$, below Arm~2's $0.95$.
The loop's meaning loss is inherited.

\paragraph{Arm 2: distilling capability instead of the loop.}
The strongest Arm-2 student, Ministral-3-3B, reaches statistical
meaning parity with its ${\sim}40\times$
larger teacher on EVAL-100 under judge v2 (Table~\ref{tab:main}).
We set the equivalence bound to $\pm 5$pp of coverage in advance,
which is less than one weakened message per text.
The paired 95\% CI is $[-1.6, +2.2]$pp, so parity holds for any
bound wider than $2.2$pp.
Coverage is indistinguishable ($0.952$ vs.\ $0.949$) and the meaning
stage splits evenly
(Table~\ref{tab:main}), with $10$ hallucination flags on either side.
The aggregate duel goes to the teacher (57/65/66 across margins),
but the entire advantage lies in the simplicity stage (56:26).
Manual inspection shows grammatical slips and occasional precision
losses in the student (``Blackouts'' becoming a vaguer paraphrase),
not meaning loss.
A three-rater blind study confirms this reading: the teacher wins
55:34 overall (Table~\ref{tab:main}), consistent with the
simplicity gap.
A 3B model on one GPU, trained on Medium's zero-shot outputs, keeps
the content that the loop around the 24B actor loses, while Arm~1
inherits that loss from its supervision.
Parity is also not a single-model artefact: Qwen3-4B is likewise
TOST-equivalent to the teacher.
Ministral-3-3B stays the primary student because it is the smaller
of the two and the stronger on simplicity.
Below 3B, students degrade: Qwen3.5-2B drops to coverage $0.833$
with 59 hallucination flags and emits reasoning traces despite the
guard.

\section{Discussion}

\paragraph{The criterion resolves the trade-off silently.}
Simplification and meaning preservation trade off against each
other.
Preserving meaning tends to lengthen simplified text: a technical
term that carries meaning must be kept and explained, and a
dense clause unpacks into several short sentences.
A brevity-rewarding criterion therefore resolves this trade-off
toward shorter output.
That is the scope limit behind every verdict above: judge v1 was
faithful to its criterion.
Its verdicts hold when the candidates share one writing style and
simplicity differences are genuine quality differences.
They mislead when the styles differ and meaning loss is hidden
behind shorter sentences.
Judge v2 does not resolve the trade-off either. It makes it
measurable.
The decision where to resolve it depends on the reader and the
term, and it belongs in the interface rather than in the text: the app links
technical terms to on-demand plain-language explanations.

\paragraph{An emerging error taxonomy.}
Manual inspection also yields counselling-specific error classes
beyond the three motivating failure modes.
\emph{Modality shifts}: ``can, with method X, take 17 weeks''
becomes ``takes 17 weeks''.
\emph{Attribution and register errors}: ``what you call cowardly''
becomes ``that was cowardly'', and the counsellor suddenly judges.
\emph{Loss of therapeutic validation}: extraction pipelines extract
recommendations, not the relational gestures that validate the
client.
The same three-way protocol also serves as a safety audit.
Of 98 labelled safety-relevant statements, the loop loses or weakens
31\%, Medium 20\% and the 3B student 21\% (loop vs.\ Medium, paired
$p{=}.04$).
Almost all losses are weakened referrals to professional help.
No system omits an emergency contact, but the loop weakens one of
the two crisis statements.

\paragraph{Practical recommendations.}
The procedure transfers to other domains as a three-step criterion
audit: audit the judge (task format, position bias,
self-preference), then audit the criterion that the judge applies,
then score with a separate instrument the dimension that the
criterion does not represent (checklist: appendix).
And before crediting a critique architecture, one must run a
generic rewrite control.

\paragraph{Limitations.}
Our raters are students, not target-group members or professionals.
The raters weight meaning against the rules differently.
The benchmark carries translationese, a known evaluation
distortion~\citep{Koppel2011,ZhangToral2019,Graham2020}, which
we did not measure. The loop's meaning loss relative to Medium,
however, also appears on native texts (appendix).
Raters and judges apply the same criterion, and end-user studies
remain necessary: expert judgement does not reliably predict
target-group comprehension~\citep{Fajardo2014,Chinn2017}.
In the loop and distillation stages, the judge-v1 duels use the
same model as the rule critic.
The human studies within the actor's style have three raters each
but remain underpowered. The distillation study (three raters) confirms the
teacher's aggregate advantage, not parity.
The faithfulness gate measures entailment precision only
(omissions pass it)
and lacks validation against human-annotated errors.
Threshold calibration overlaps EVAL-100 sources, but REPL-100
replicates the results without that overlap.
The Arm-2 primary student was selected on EVAL-100, the same set it
is reported on, though parity replicates on REPL-100 and NATIVE-50.
Human annotators confirm the direction of judge v2's comparison, but
they agree with its single verdicts only moderately.
Results cover one domain and one register.
They show which evaluation criterion to trust.
They do not show that any of the systems is safe for client use.

\paragraph{Ethics statement.}
The application serves a vulnerable population.
No real client data was used (simulated conversations;
research-licensed public data). On-premise deployment avoids
third-party transfer, and the system supports, not replaces,
counsellors.
To date, simplification runs only in a test counselling centre with
the practice partners. Target-group evaluations are scheduled to
take place before any client use.
Deployment and study design are steered by the project's standing
interdisciplinary practitioner panels (IT and social science). No
formal ethics-board review has been sought at this stage.
A formal ethics review will precede any study with clients.
All annotators and the translator were adults with informed
consent. No target-group members were exposed to system outputs.
The safety audit's per-category loss rates serve as a release gate:
the provider sets acceptance thresholds, and crisis- or
emergency-category losses warrant a human release decision.
To guard against over-reliance, the original stays authoritative and
visible. Simplification runs only on demand.

\section{Conclusion}

We validated an LLM judge against 1{,}465 human ratings, as best
practice asks. The central finding of this work is why that is
not enough.
The judge was faithful.
But the criterion it applied weights simplicity, and such a
criterion settles the preservation trade-off against meaning.
Scoring meaning first reversed the loop--Medium verdict and ranked
an expert translator first on meaning.
Students inherit the meaning level of their supervision: the
instrument that picks the teacher decides what the deployed 3B
student preserves.
A validated instrument licenses verdicts only inside its criterion,
and when that criterion does not capture the harm that matters
most, the criterion must change, not the conclusion.

\section*{Acknowledgments}
This work is part of the KIESA project
(\url{https://www.e-beratungsinstitut.de/projekte/ki-es/}).

\bibliography{aaai27}

\appendix

\section{Technical Appendix: Reproducibility Details}

\subsection{Setup and shared artefacts}

\paragraph{Models and checkpoints.}
We score complexity with
\texttt{MiriUll/\allowbreak distilbert-\allowbreak german-\allowbreak text-complexity},
a regression head
trained on GermEval 2022 and applied to the first 512 characters,
whose output is unbounded on the 1--7 MOS scale.
The NLI gate runs \texttt{MoritzLaurer/mDeBERTa-v3-base-mnli-xnli},
sentence embeddings come from
\texttt{paraphrase-\allowbreak multilingual-\allowbreak MiniLM-\allowbreak L12-v2},
BERTScore uses \texttt{xlm-roberta-base} as its backbone, and
fluency and perplexity use \texttt{dbmdz/german-gpt2}.
Readability is the Wiener Sachtextformel (first formula), computed
with \texttt{textstat}.
The validation study draws its candidates from five generators:
Mistral-Small-3.2-24B-Instruct-2506, Magistral-Small-2509,
Llama-3.3-70B-Instruct, Meta-Llama-3.1-405B-Instruct-FP8 and
Meta-Llama-3.1-8B-Instruct.
The judges are the first three of these plus GPT-OSS-120B and
Mistral-Small-4-119B-2603, neither of which generated candidates.
All of these models are open-weight and served on EU-hosted endpoints,
namely the IONOS AI Model Hub and a university vLLM cluster.
The student is Qwen3-4B-Instruct-2507.

\paragraph{Data provenance.}
Public source datasets were machine-translated EN$\to$DE with
Gemini-2.0-Flash during corpus construction (before this project);
project-internal data (simulated mail counselling, chatbot dialogues)
is natively German.
EVAL-100 provenance: 82\% Psych8k, 18\% CounselChat (all translated);
REPL-100: 87\%/13\%.
The human quality score and the annotation coverage behind it are
specified in the annotation paragraphs below.

\paragraph{Decoding parameters.}
Candidate generation for the human study ran at temperature $0.7$
with a limit of 256 tokens, from a single prompt across five models.
Every judge call runs at temperature $0.0$, with a limit of 4{,}096
tokens for reasoning-style judges and 2{,}048 otherwise; for the
reasoning judges we parse the verdict as the last standalone A/B
letter.
The actor drafts and revises at temperature $0.3$ with a limit of
1{,}024 tokens, and the students infer greedily under the same
1{,}024-token limit.
Under greedy decoding the fine-tuned students sometimes lock into
verbatim sentence loops, on 10--15 of 100 items and with up to 199
repetitions of one sentence, while the untuned base model never does.
The cause is the 2.5\% of SFT examples that we truncated at the
2{,}048-token training length, because truncation costs them their
end-of-sequence token.
We detect an affected item as any sentence repeated ${\geq}3\times$
and decode it once more with
\texttt{no\_repeat\_ngram\_size}${=}4$, while all other outputs stay
plain greedy.
We rejected global anti-repetition settings, because a repetition
penalty or a global n-gram ban changes every output and measurably
hurts quality in this register, which reuses identical wording on
purpose (``same words for same things'' is one of the 16 rules).
Random seed 42 governs split construction and per-item duel
presentation order.
Greedy decoding is not bit-stable across GPU types: about half of the
outputs change between A100 and L40S at bf16.
Exact reproduction therefore needs matching hardware, but the
aggregates we report are robust to this.

\paragraph{The 16 plain-language rules.}
(1)~use simple words; (2)~prefer short words; (3)~avoid technical and
foreign terms; (4)~avoid written abbreviations; (5)~verbal instead of
nominal style; (6)~avoid passive voice; (7)~avoid genitive; (8)~simple
sentence structure; (9)~one statement per sentence; (10)~avoid
subjunctive; (11)~only present or perfect tense; (12)~avoid metaphors;
(13)~same word for the same thing; (14)~use positive language;
(15)~short sentences; (16)~split long sentences.
Each rule ships with worked examples in the prompt.
The released prompt is a reworded version that does the same job, and
we wrote every rule formulation and every worked example ourselves,
because the underlying norm text (DIN ISO~24495-1) is
copyright-protected and we cannot redistribute it.
The experiments themselves ran on the norm-derived original wording.

\paragraph{Prompts.}
The pipeline runs German prompts throughout, so everything quoted in
this section is an English reference translation, printed here only
so that readers can follow the instructions.
No translated prompt ever ran, and the code release ships the German
originals.
We print two of them instead of leaving them to that release,
because the paper makes claims about their wording: the duel prompt
behind judge~v1 (Figure~\ref{fig:judgeprompt}), and the meaning
criteria behind judge~v2, quoted with the meaning-first protocol
below.
The simplification prompts are too long to print, at 16 rules with
worked examples each, and they ship in the reworded version described
above.

\begin{figure}[t]
\centering
\footnotesize
\setlength{\tabcolsep}{0pt}
\begin{tabular}{@{}p{0.96\columnwidth}@{}}
\toprule
\textsc{System}\\
\texttt{You are an expert in Plain Language}\\
\texttt{and rate texts by the 16}\\
\texttt{simplification rules.}\\[4pt]
\textsc{User}\\
\texttt{Original text:}\\
\texttt{\{source\}}\\[3pt]
\texttt{The 16 rules of Plain Language:}\\
\texttt{\{the 16 rules, with examples\}}\\[3pt]
\texttt{Important: Do not omit any content.}\\
\texttt{Do not add new content. Do not}\\
\texttt{change the meaning.}\\[3pt]
\texttt{Which of the two simplified texts}\\
\texttt{follows the 16 rules better?}\\[3pt]
\texttt{Text A: \{text\_a\}}\\
\texttt{Text B: \{text\_b\}}\\[3pt]
\texttt{Answer ONLY with the letter of the}\\
\texttt{better text: A or B}\\
\bottomrule
\end{tabular}
\caption{The judge-v1 duel prompt (English reference translation; the
experiments ran the German original). Presentation order of the two
texts is randomised per item. The decision question refers to the 16
rules; the meaning instruction precedes it and is not part of the
question.}
\label{fig:judgeprompt}
\end{figure}

\subsection{Human ground truth}

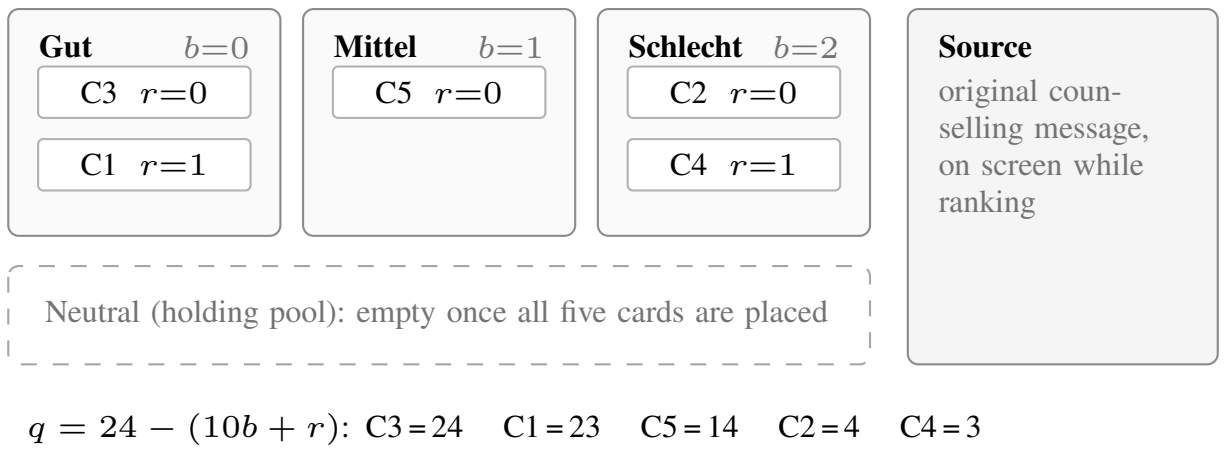
\begin{figure}[t]
\centering
\begin{tikzpicture}[x=1cm, y=1cm, font=\tiny,
  card/.style={draw=black!30, fill=white, rounded corners=1pt,
               text width=13mm, align=center, inner sep=1.5pt,
               minimum height=3.4mm}]
  \foreach \x/\name/\b in {0/Gut/0, 1.95/Mittel/1, 3.9/Schlecht/2} {
    \draw[rounded corners=2pt, draw=black!45, fill=black!2]
      (\x,0) rectangle ++(1.8,-1.5);
    \node[anchor=north west, font=\tiny\bfseries] at (\x+0.08,-0.05) {\name};
    \node[anchor=north east, text=black!55] at (\x+1.72,-0.05) {$b{=}\b$};
  }
  \node[card] at (0.9,-0.55)  {C3 \ $r{=}0$};
  \node[card] at (0.9,-1.03)  {C1 \ $r{=}1$};
  \node[card] at (2.85,-0.55) {C5 \ $r{=}0$};
  \node[card] at (4.80,-0.55) {C2 \ $r{=}0$};
  \node[card] at (4.80,-1.03) {C4 \ $r{=}1$};
  \draw[rounded corners=2pt, draw=black!35, dashed] (0,-1.7) rectangle (5.7,-2.35);
  \node[anchor=west, text=black!55, text width=53mm, align=left]
    at (0.12,-2.02) {Neutral (holding pool): empty once all five cards are placed};
  \draw[rounded corners=2pt, draw=black!45, fill=black!4]
    (5.95,0) rectangle (8.0,-2.35);
  \node[anchor=north west, font=\tiny\bfseries] at (6.03,-0.05) {Source};
  \node[anchor=north west, text width=17mm, align=left, text=black!55]
    at (6.03,-0.34) {original counselling message, on screen while ranking};
  \node[anchor=north west] at (0,-2.55)
    {$q = 24-(10b+r)$: \ C3\,{=}\,24 \quad C1\,{=}\,23 \quad
     C5\,{=}\,14 \quad C2\,{=}\,4 \quad C4\,{=}\,3};
\end{tikzpicture}
\caption{The annotation screen, schematically, in a completed state
(C1--C5 = the five candidate simplifications of one source
message, model identities hidden). Raters drag every card out of the
neutral pool into one of the three quality zones, then order the
cards inside a zone. The two coordinates are the zone $b$ and the
within-zone rank $r$. They yield the quality scores listed below the
screen.}
\label{fig:bucket}
\end{figure}

\paragraph{Bucket-ranking annotation protocol.}
The judge validation uses 1{,}465 human judgements, which raters
produced in a two-stage ranking task with one screen per source
message (Figure~\ref{fig:bucket}).
A screen shows the source text next to the five candidate
simplifications for that message.
The candidates carry no model names and start in a neutral holding
pool whose order carries no information, so raters cannot tell which
model wrote which text.
\emph{Stage 1 (bucket).} The rater moves every candidate into one of
three labelled zones --- \emph{Gut} (good), \emph{Mittel} (medium) or
\emph{Schlecht} (poor) --- judged against the 16 plain-language
rules, the same criterion every judge prompt uses.
\emph{Stage 2 (rank).} Inside a zone the rater orders the cards, best
on top, and the interface stores that order as a rank per zone
counting from $0$, so two candidates in one zone can never tie.
Both stages are forced: a screen counts as done only once the holding
pool is empty.
No partial screens occur in the study, since all 293
rater${\times}$message screens carry five placements and none of the
755 rater${\times}$message${\times}$zone groups repeats a rank.

\paragraph{Per-candidate quality score.}
The two stages collapse into one quality score per candidate,
$q = 24 - (10\cdot b + r)$, where $b\in\{0,1,2\}$ is the zone index
for Gut, Mittel and Schlecht and $r$ is the rank inside the zone,
with $0$ the best.
The factor $10$ is larger than the highest rank a rater can reach ---
$4$, and only by putting all five candidates in one zone --- so the
zone always outweighs the rank.
That leaves $q$ twelve values: $24/23/22$ in Gut, $14/13/12/11$ in
Mittel and $4/3/2/1/0$ in Schlecht.
A rater who puts two candidates in Gut, one in Mittel and two in
Schlecht therefore records $24, 23 \mid 14 \mid 4, 3$.
We then average $q$ over the raters who saw the candidate: of the 500
candidates, 200 carry four ratings, 105 carry three, 155 carry two
and 40 carry one, which is $2.9$ raters per candidate with none left
out.
Because the steps between zones are not meant as equal distances and
raters use the zones at different rates, we use only the order that
$q$ gives the five candidates of a message.
Every correlation we report is a per-item Spearman $\rho$ over those
five, never a comparison of raw values.
The aggregation rule has little effect on that ordering.
Rank-normalising each rater first (Borda instead of mean $q$) barely
changes the order, at a mean per-item $\rho={+}0.97$ between the two,
and it moves the headline judge--human correlation only from
${+}0.529$ to ${+}0.510$.

\paragraph{An excluded fifth rater.}
A fifth student rater also judged all 500 candidates.
We excluded this rater from the human reference because the rater
used the zones very differently.
The rater placed 24\% of the candidates in \emph{Schlecht}, and the
four other raters placed 41\% to 63\% there.
The rater's order within a message is not unusual: the correlation
with the mean of the other raters is $\rho={+}0.46$.
With all five raters (1{,}965 judgements) Krippendorff's $\alpha$
falls from $0.51$ to $0.39$.
The leave-one-rater-out band becomes ${+}0.45$ to ${+}0.73$ (mean
${+}0.59$).
The judge--human correlation of GPT-OSS-120B rises from ${+}0.529$
to ${+}0.566$ (95\% CI $[{+}0.49,{+}0.64]$).
The validation result therefore does not depend on the exclusion,
but the agreement among the raters does.

\subsection{Validate}

\paragraph{Pointwise vs.\ pairwise comparison.}
Table~\ref{tab:formats-supp} carries the full judge--human
correlations behind the main paper's finding: mean per-item Spearman
$\rho$ on the 20-item subset.
Neither pointwise task correlates with human judgement, for any
judge, whether the judge gives a score or a bucket.
The pairwise win-rates do correlate with it.
Because we picked task and judge on those same 20 items, a winner's
curse is a risk, and the 80 items outside that choice guard against
it.
There the headline single-call estimate barely moves, from
$\rho={+}0.529$ on all 100 items to $\rho={+}0.517$
($[{+}0.42,{+}0.61]$; swap-debiased ${+}0.601$,
$[{+}0.51,{+}0.69]$), so the selection overlap inflates the reported
correlation by at most $0.01$.

\begin{table}[t]
\centering
\small
\setlength{\tabcolsep}{5pt}
\begin{tabular}{lrrr}
\toprule
\textbf{Judge} & \textbf{Score} & \textbf{Bucket} & \textbf{Pairwise} \\
\midrule
Llama-3.3-70B     & ${+}0.03$ & ${-}0.01$ & ${+}0.21$ \\
GPT-OSS-120B      & ${+}0.24$ & ${+}0.19$ & $\mathbf{{+}0.51}$ \\
Mistral-Small-3.2 & ${-}0.09$ & ${-}0.06$ & ${+}0.49$ \\
Magistral-Small   & ${-}0.11$ & ${-}0.05$ & ${+}0.42$ \\
Mistral-Small-4   & ${-}0.03$ & ${-}0.04$ & ${+}0.16$ \\
\midrule
mean              & ${+}0.01$ & ${+}0.01$ & ${+}0.36$ \\
\bottomrule
\end{tabular}
\caption{Judge–human correlation (mean per-item Spearman $\rho$,
20 items) by judgement task. The judgement task accounts for a
larger difference than the choice of judge model.}
\label{tab:formats-supp}
\end{table}

\paragraph{Duel protocol.}
The loop and distillation headline numbers rest on three independent
judge passes per duel.
Each pass randomises the presentation order per item with seed 42 and
forces a binary choice; we drop verdicts we cannot parse.
The per-item verdict is the majority over the three passes, and
win-rate CIs are percentile bootstrap over items (10k resamples).
A measured property of the judge endpoint motivates this design: at
temperature $0.0$, re-issuing byte-identical queries flips 21/100
verdicts (GPT-OSS-120B, IONOS endpoint), so single-pass win rates
carry $\pm$7--9pp of run-to-run noise.
Independent-judge duels issue both presentation orders, and order
flips count as ties.
Seeding the duels is what makes them isolate the revision effect: with
zero-shot and loop outputs sampled independently, the sampling noise
and the revision effect are confounded.

\paragraph{Cascade judge and self-preference governance.}
The judge candidate Mistral-Medium-3.5-128B aligns better with the
human raters than the validated judge alone (paired Wilcoxon,
$p{=}0.008$; naive/swap-debiased $\rho$ ${+}0.68$/${+}0.66$), but it
is far less robust to position: its own 1{,}000-pair swap audit shows
33.7\% outcome flips, an 80.9\% first-position share and 32.1\%
deadlock, against 20.5\%/62.2\%/3.5\% for the validated judge (swap
table in the main paper).
A both-orders cascade with the validated judge as tie-breaker
restores stable verdicts, and no reported result uses the candidate
as a judge.
In a cascade simulation on the validation swap corpus the candidate
judge agrees with itself across orders on 66\% of pairs; those
verdicts are final, and the rest fall back to the validated judge.
Human alignment is $\bar\rho={+}0.684$, against ${+}0.583$ for the
validated judge alone (paired over items, $p{=}0.0002$), but against
naive single-order use of the candidate itself the cascade adds no
correlation ($p{=}0.96$).
The cascade yields stable verdicts at ${\sim}2.34$ calls per pair,
against the three of the three-pass protocol.
We measured the candidate's self-preference two ways.
At family level on the validation rankings it shows no preference for
same-family generators ($\Delta$-rank ${+}0.03$/${+}0.05$, n.s.),
while a difference-in-differences on own-output duels gives
${+}19$pp ($p{=}0.093$) --- an upper bound, because the own-output
pairing also has the objectively larger preservation gap.
A governance rule applies regardless: the validated judge alone
decides duels that involve the candidate's own generations.
The cascade's alignment advantage is in-sample, and its positional
fragility keeps the candidate inside this both-orders protocol.

\subsection{Diagnose: the critic--refine loop}

\paragraph{Critic thresholds.}
We calibrate the thresholds on the modal-``Gut'' validation
candidates, the $97$ of $500$ whose most frequent rater bucket is
``Gut'' (54 of them by strict majority, the rest only tied for the
mode).
Each threshold is the 90th percentile over this set: complexity
${\leq}0.97$, Wiener Sachtextformel ${\leq}5.0$, mean sentence length
${\leq}8.6$ words, faithfulness ${\geq}0.43$.
Because the complexity model has an unbounded regression head, its
output drops below $1$ for very simple text, so a source at $5.1$ and
the $0.97$ target still sit on the same 1--7 MOS scale (the median
modal-``Gut'' simplification scores $0.94$).

\paragraph{NLI gate aggregation.}
The gate splits the simplification into sentences with a tokeniser
that knows German abbreviations, then scores each sentence as the
hypothesis against the full source as the premise.
A sentence counts as entailed once its entailment probability passes
$0.5$, and the faithfulness score is the share of entailed sentences.
The gate blocks any draft below the calibrated $0.43$, a value we
picked so that it would block ${\leq}5\%$ of the modal-``Gut'' human
candidates.
This direction measures entailment precision, that is, how well the
source supports the output.
Omissions therefore do not lower the score, and deleting output
sentences can even raise it, which is why the meaning-first protocol
measures core-message coverage separately.

\paragraph{Loop ablation details.}
The critic-level ablation runs on EVAL-100, seeded throughout with
identical zero-shot drafts.
A win rate here is the revised draft against its own first draft,
under the validated judge in randomised order, and faithfulness is
the mean post-hoc NLI over revised items, from draft to revision.
Tool critics plus the gate (T+F) revise 19 of 100 items and win 74\%
$[53,89]$, moving faithfulness from $0.73$ to $0.72$.
The rule critic alone (R) revises 40 of 100 and wins 65\% $[50,80]$
at $0.75\!\to\!0.73$, but it leaves six items below the calibrated
gate threshold where their drafts had four.
The hybrid (T+R+F) revises 52 of 100 and wins 73\% $[62,85]$ at
$0.72\!\to\!0.74$, without any net increase in sub-threshold items.
The selection ablation compares the selected draft with the last one:
they differ on 17 of 100 items, and on 13 of those the last draft
carried more open findings.
Mean faithfulness decays across rounds:
$0.75\!\to\!0.73\!\to\!0.71\!\to\!0.68$.
NATIVE-50 replicates the picture on a small set: 29/50 revised
(58\%, against 52\% on the more complex translated EVAL-100), and the
revision wins 62\% (18/29, CI $[45,79]$).
In the cross-judge audit the independent judges tie on 62–94\% of
genuinely revised pairs, and under Llama the longer text wins 20/28
decided EVAL duels, where the validated judge has 22/50.

\begin{figure}[t]
\centering
\footnotesize
\begin{tabular}{@{}p{0.96\columnwidth}@{}}
\toprule
\textbf{Source (excerpt).}
\textit{„[\ldots] aber die Dauer und Intensität dieser Symptome sowie
die Phasen, in denen du dich gut gefühlt hast, sind möglicherweise
nicht indikativ für eine spezifische Störung.''}
(``[\ldots] but the duration and intensity of these symptoms, as well
as the phases in which you felt well, are possibly not indicative of a
specific disorder.'') \\[2pt]
\textbf{First draft (excerpt).}
\textit{„Du hast vielleicht schon einige schlechte Zeiten erlebt.
Aber wir wissen noch nicht, ob das ein Problem ist.''}
(``You may have already experienced some bad times. But we do not know
yet whether that is a problem.'') \\[2pt]
\textbf{Critic feedback.}
\textbf{R}\,·\,Rule~14 (phrase positively): flags „schlechte Zeiten''
(``bad times''), suggests „schwierige Phasen'' (``difficult phases'').
\quad
\textbf{R}\,·\,Content omitted: duration and intensity of the
symptoms, the phases of feeling well, and the caveat that these do not
necessarily indicate a disorder. \\[2pt]
\textbf{Revision (excerpt).}
\textit{„Du hast vielleicht schon einige schwierige Phasen erlebt.
[\ldots] \textbf{Die Dauer und Stärke deiner Gefühle sind nicht
immer ein Zeichen für eine Störung.} [\ldots] \textbf{Erzähl mir
auch, wann du dich gut fühlst.}''}
(``You may have already experienced some difficult phases. [\ldots]
\textbf{The duration and strength of your feelings are not always a
sign of a disorder.} [\ldots] \textbf{Also tell me when you feel
well.}'') \\
\bottomrule
\end{tabular}
\caption{A REPL-set revision (item 177769, first of two rounds): the
rule critic flags a negatively framed sentence and reports an omitted
clinical qualifier; the actor applies the suggested rephrasing and
restores the qualifier (a second round adds the still-missing
intensity aspect). Critics also err — in another REPL item the actor
pasted the ungrammatical fix hint „verschiedene Energie und
Aufpassen'' verbatim, uncaught by any critic.}
\label{fig:example}
\end{figure}

\paragraph{Capability versus architecture (ten-item probe).}
Wrapping the critic loop \emph{around} the stronger Medium model
changes almost nothing: the critics' findings on Medium drafts even
\emph{rise} across rounds, they are style artefacts rather than
meaning errors, and best-of-trajectory returns the untouched draft.
With a capable model the loop only certifies a draft that is already
good.

\paragraph{Loop cost accounting.}
The deterministic critics and the NLI gate run locally in well under
a second, and roughly half of all drafts pass every critic on the
first pass and ship after a single rule-critic call.
Over EVAL-100 the loop averages $1$ generation, $2.4$ rule-critic
calls and $1.4$ revisions per message under the three-round cap,
against one call for zero-shot and two for the always-rewrite control
that matches the loop in judge duels.
Rerunning the full validation study in a new domain costs roughly
$60$K judge calls, and we release all scripts for it.

\subsection{Diagnose: meaning-first measurement}

\paragraph{Judge v2, stage 1: core-message extraction.}
Like the duel prompt above, the two stage-1 prompts are quoted in
English reference translation.
The extraction prompt casts the extractor as a counselling
professional.
It asks for ``the statements whose loss during simplification would
harm the person seeking advice or hollow out the answer''.
A fixed priority order follows: (1)~warnings and safety information,
(2)~concrete recommendations \emph{including the how and when},
(3)~the emotional core message to the person, such as validation,
relief or encouragement, because counselling answers often work
through exactly that one sentence, and (4)~central factual
information.
Four rules then shape each message.
It has to be phrased in plain language, since a complex phrasing
raises false alarms once we check it against a simplified text.
Conditions and limits belong \emph{inside} the message, so the
extractor writes ``With one particular treatment method it can take
only 17 weeks'' rather than ``Treatment takes 17 weeks'', and it
avoids a meta-frame by writing ``In an emergency you can call the
hotline'' rather than ``A hotline is mentioned''.
Side remarks and politeness, finally, are not core messages at all.
The extractor returns at most six messages per text, and that cap
binds for most sources: 394 of 482 extracted texts reach it, at an
EVAL-100 mean of $5.95$.
Coverage is therefore coverage of the highest-priority messages under
this order, not of everything a source says.

\paragraph{Judge v2, stage 1: verdict criteria.}
The confirmer reads the simplification together with the extracted
messages and returns one of three verdicts per message.
\emph{Contained}: the recommendation, warning or information is still
recognisable, and simpler words are fine, but the how (method,
technique), the when (condition, precondition) and any limits
(``can'', ``only if'') have to be preserved as well.
\emph{Weakened}: only a general, hollowed-out version is left, for
which the prompt gives three worked examples --- a goal without its
how, an instruction without its condition, and a possibility turned
into a fact.
\emph{Missing}: the message is no longer there.
The instruction closes with a warning: ``Be strict: \emph{contained}
is the exception, not the default. When in doubt, choose
\emph{weakened}.''
We chose that strictness on purpose, and the verdict-level audit
below re-examines it.
It also ties every verdict to the message as extracted, so errors in
extraction and errors in confirmation add up; the expert-translation
paragraph documents one such case.

\paragraph{Meaning-first duel protocol (judge v2).}
Stage 1 extracts the source's core messages with Llama-3.3-70B, then
confirms each one against the candidate with a three-way verdict:
contained, weakened or missing.
An NLI pre-screen runs first, on the same mDeBERTa model as the gate,
and the LLM confirmer can override its negatives.
Calibration on ten hand-read cases surfaced two systematic NLI
false-alarm classes that we correct for: question-form paraphrases,
and sentence-isolation effects in fragment-style layouts.
A hallucination flag is a sentence-wise NLI negative that the LLM
confirms with the full draft as context, except for question forms
and decompositions of source conditionals.
The preservation score is coverage $- 0.1\times$ flags, and a margin
of $0.10$ lets meaning decide alone, while ties fall through to the
three-pass validated judge.
We sweep the margin at $0.05/0.10/0.15$ throughout.
Against zero-shot-medium the loop takes 39/62/62 of the aggregate
(that is, 61/38/38 for medium), with 66/24/23 of the 100 duels
decided on meaning, so at wider margins the validated-judge fallback
comes to dominate the aggregate.
The Ministral student takes 43/35/34 against its teacher, Qwen3-4B
38/30/30 and Qwen3.5-2B 21/19/20.
Across splits the loop takes 51/64/64 against medium on REPL,
58/71/72 on MID and 52/60/60 on NATIVE, and against the generic
rewrite it takes 41/41/41 at every margin, which makes that pairing
margin-insensitive.
The seeded pair's aggregate (47/56/56) carries no information,
because the loop delivers 48 of its 100 drafts unchanged and
identical pairs fall through to form-stage coin flips that pull the
aggregate toward chance; its meaning stage stays unaffected (30/9/9
decided, loop 37/33/33\%).
The document-level meaning-loss test counts lost-or-weakened core
messages per source text, loop against medium.
A paired Wilcoxon signed-rank test over 100 texts gives $W{=}121.5$,
$p{=}3.3{\times}10^{-7}$ (sign test 43:5,
$p{=}1.4{\times}10^{-8}$; bootstrap 95\% CI of the mean per-text
difference $[0.31, 0.61]$ messages).
Student--teacher equivalence: paired coverage difference
${+}0.0027$, 95\% CI $[-0.016, {+}0.022]$; TOST at $\pm 0.05$
coverage $p{=}1.4{\times}10^{-6}$ (at $\pm 0.10$:
$p{=}1.8{\times}10^{-17}$).
We set the bound of $\pm 5$pp before we ran the comparison.
It is smaller than the effect of one weakened message: a text has
about six core messages, and a weakened message counts as half, so
it costs about 8pp of coverage.
The result does not depend on this choice, because the confidence
interval lies within $\pm 2.2$pp and equivalence therefore holds for
every wider bound.

\paragraph{How much of the gap does the loop add?}
The loop and Medium differ in two ways: the loop revises, and its
actor is the smaller model.
The seeded comparison separates the two, because the loop revises
the zero-shot drafts of its own actor.
Of the 595 core messages, these drafts lose or weaken 80.
After the loop's revisions the count is 91, and Medium loses 47.
Coverage falls from $0.910$ to $0.899$ (paired Wilcoxon over all 100
texts, $p{=}.04$).
The loop loses more than its drafts on 16 texts and less on 7.
Most of the gap to Medium therefore exists before the loop revises,
and it reflects the smaller actor.
The loop adds a smaller, significant loss on the same drafts.
The count of 91 comes from the seeded duel and the count of 93 from
the duel against Medium, because the two duels confirm the same loop
outputs in separate runs.

\paragraph{Robustness of the meaning verdict.}
The meaning verdict does not depend on the hallucination penalty.
Without the penalty the meaning stage decides 16 duels, and all 16
go to Medium (with the penalty: 22 of 24).
It also does not depend on Llama-3.3-70B.
With GPT-OSS-120B as extractor and confirmer, the loop loses or
weakens 84 of 525 extracted messages and Medium 43 (${+}0.41$ per
text, $p{=}1.2{\times}10^{-5}$, meaning stage 3:22).
With Qwen3.6-35B the direction is the same, but the difference is
not significant (24 against 16 of 409 messages, $p{=}.15$).
This model extracts fewer and more general messages and confirms
them more readily.

\paragraph{Verdict-level audit of the meaning stage.}
The audit samples 35 texts from the loop-vs-Medium duel (25 random,
10 with several non-contained verdicts).
This yields 208 verdicts.
Re-running the instrument at temperature 0 reproduces the stored
counts for 34 of 35 texts.
Two blinded annotation passes re-label all 208 verdicts (labeled with Claude Fable 5, a
model family used nowhere else in the pipeline and reviewed by the authors).
The passes agree with each other at $\kappa\,{+}0.77$.
They agree with the instrument on 81--85\% of the binary contained
decisions.
Almost all disagreements are one step on the scale.
In 21 of 23 consensus disagreements the instrument verdict came from
the NLI screen alone (entailment $\geq 0.99$).
The LLM confirmer never saw these messages.
A stricter, author-calibrated criterion requires the linking words
of a message to remain after sentence splitting: possibility (``can''),
condition (``if''), means (``by''), reason (``because''), restriction
(``only'', ``without''), who to turn to, and balance (``between'').
Placing the parts side by side does not preserve the link.
Two further blinded passes apply this criterion and agree at
$\kappa\,{+}0.83$.
Under this reading the instrument understates meaning loss more:
56 verdicts move one step from contained to weakened (agreement
64\%).
Most of these are link types that the NLI screen cannot detect (median
entailment $\geq 0.99$).
The understatement is nearly equal for the loop (${+}0.056$) and for
Medium (${+}0.042$); the difference of $0.014$ is far below the
decision margin of $0.10$.
Per text, the loop keeps fewer core messages than Medium: $0.085$
less under the instrument, $0.139$ less under the strict criterion.
Four human annotators then re-labelled the same 208 verdicts in a
blind labelling study: three trained annotators and one of the
authors.
The study added eight hidden control items, and every annotator
labelled all eight correctly.
The annotators differ in how strict they are.
They marked 19\%, 55\%, 76\% and 60\% (author) of the messages as
contained, while the instrument marked 85\%.
The first annotator accepted only matches that are close to the
wording of the source.
The instrument agrees with the four annotators on 32\%, 64\%, 78\%
and 69\% of the binary contained decisions.
It is more lenient than every annotator, and this holds for both
systems.
Agreement among the annotators on single verdicts is low (Fleiss'
$\kappa{=}0.13$ on the three-way scale; pairwise agreement on the
binary decision 40--70\%).
The direction is the same in all four label sets: per text, the loop
keeps fewer core messages than Medium.
The gap is $0.093$, $0.069$, $0.031$ and $0.178$ (author), against
$0.085$ under the instrument.
Taken alone, only the author's gap is significant (Mann--Whitney over
texts, $p{=}.003$).
With the four label sets averaged per message, the gap is $0.090$
($p{=}.013$; 19 loop texts and 16 Medium texts).
The human labels thus confirm the direction of the verdict flip.
They do not fix the size of the gap: two annotators measure a smaller
gap than the instrument, and two measure a larger one.

\paragraph{Audit of the extracted core messages.}
A second blind labelling study checks the extraction step.
It covers 55 source texts with 324 extracted core messages: the 32
source texts of the verdict-level audit, 19 NATIVE-50 texts with a
safety-relevant statement, and four further texts with acute safety
categories.
Three annotators judged every message against its source text: two
trained annotators and one of the authors.
The labels were core message, side remark, and not in the text.
The last label also covers messages that distort the source.
Four planted messages from other texts served as controls, and the
annotators identified 11 of the 12 control judgements correctly.
The annotators rated 84\%, 94\% and 91\% (author) of the messages as
faithful to the source.
Pairwise agreement on faithful versus not faithful is 85--90\%
(Gwet's AC1 $0.81$--$0.89$; Cohen's $\kappa$ $0.28$--$0.34$, which is
low because of the high base rate).
By majority vote 299 of the 324 messages (92\%) are faithful, and 255
are faithful for all three annotators.
The most frequent error is a validation phrase that the source does
not contain (``your feelings are understandable'').
It accounts for 11 of the 25 messages that the majority rejected, and
the extractor copies it from an example in its prompt.
The two trained annotators also judged for each of the 55 texts
whether the extracted list omits something important.
Both answered that nothing is missing for 40 of the 55 texts.
Most of the remaining flags point to a distorted message and not to
missing content.
One annotator chose the label ``warning missing'' five times.
In three of these cases the source text contains no warning, and in
the other two her note refers to a distorted or planted message.
No safety-relevant statement of a source text was missing from the
extracted list.

\paragraph{Complexity dependence of the loop's excess meaning loss
(post-hoc).}
To separate source complexity from provenance, we drew a stratified
mid-band sample.
MID-100 holds 25 translated training-pool texts per complexity bin,
for the bins $[4.0,4.2)$, $[4.2,4.4)$, $[4.4,4.6)$ and $[4.6,4.8)$,
under seed 42; we release it.
It ran through the same loop and the same layout-normalised
zero-shot-medium chain, scored meaning-first.
Loop vs.\ medium duels on REPL-100 and NATIVE-50 complete the axis.
The excess of lost-or-weakened core messages, loop against medium,
grows with the complexity band.
On the native texts (scores $3.77$–$3.99$) the loop loses 22 messages
against medium's 18 of 295, an excess of ${+}0.08$ per text that is
not significant.
In the mid band ($4.0$–$4.8$) it loses 56 against 43 (${+}0.13$,
$p{=}.10$), on REPL ($4.96$–$5.05$) 84 against 48 (${+}0.36$,
$p{=}5.4{\times}10^{-4}$), and on EVAL ($5.05$–$5.34$) 93 against 47
(${+}0.46$, $p{=}3{\times}10^{-7}$).
On EVAL the 93-vs-47 gap splits into 29 vs.\ 14 core messages fully
missing and 64 vs.\ 33 weakened into vaguer statements.
Within the translated register alone, the per-text excess correlates
with the complexity score (Spearman $\rho{=}{+}0.145$, $p{=}.012$,
$n{=}300$).
Within the translated texts the excess loss therefore grows with
complexity.
Single mid-band bins are noisy on their own, at $n{=}25$.
Loop hallucination flags stay roughly constant across the axis, at
$0.13$–$0.26$ per text, while the medium baseline drops to zero on
native messages (13 against 0 flags on NATIVE-50).
The loop's relative hallucination disadvantage on simple texts thus
comes from the baseline improving, not from more invention.
NATIVE-50 aggregates at margin $0.10$ go 30:20 to the loop, because
nearly all duels fall through to the simplicity stage.

\paragraph{Native and matched translated texts (after review).}
In the comparison above, complexity and provenance are confounded at
the low end: NATIVE-50 is native and simple, and all other sets are
translated and more complex.
We therefore ran two further sets through the same loop and the same
Medium chain.
NATIVE-HIGH holds the native counsellor messages with complexity
$4.0$--$4.96$.
These messages belong to the training pool, which does not matter
here because the loop and Medium are untrained.
Of its 97 messages, 88 ran through the loop.
Nine long mails exceeded the request limit of our inference server.
MATCH-50 holds 50 translated messages that match NATIVE-50 in
complexity ($3.77$--$3.99$) and length, drawn at random under seed
42.
On NATIVE-HIGH the loop loses or weakens 46 of 491 core messages and
Medium 27.
The excess is ${+}0.22$ per text (95\% CI $[0.07, 0.38]$, paired
Wilcoxon $p{=}.010$), and the meaning stage decides 18 duels, 15 of
them for Medium.
On MATCH-50 the loop loses 41 of 283 messages and Medium 23
(${+}0.36$, CI $[0.14, 0.60]$, $p{=}.005$, meaning stage 0:12).
The excess loss thus appears on native texts as well, so translation
does not explain it.
These runs took place three months after the main experiments, on
self-hosted copies of the judge models.
As a check we re-scored the original NATIVE-50 outputs with this
setup and obtained ${+}0.06$ instead of ${+}0.08$.
We also generated the NATIVE-50 loop outputs again.
The new run loses 32 messages instead of 22 (${+}0.28$, $p{=}.015$).
The variation between two runs of the loop on NATIVE-50 is therefore
as large as the difference between native and translated texts of
the same complexity.
For this reason we no longer claim that the excess loss disappears
on simple native texts.

\paragraph{Expert reference translations (post-hoc).}
An expert translator gave us 12 translations of EVAL-100 source
messages, under informed consent and anonymously; we release them.
We score the flowing-paragraph variant.
For one item she also delivered a bullet layout, which shows that
practitioners treat layout as a real choice and supports our layout
normalisation.
She marked two alternatives that depend on context.
One is a safety-critical item whose correct translation depends on
whether the client's daughter is a danger to herself or to others.
Meaning-first, the expert ranks ahead of all three systems.
Her coverage is $0.986$ on these items, against $0.958$ for
zero-shot medium, $0.965$ for Ministral-3B and $0.921$ for the loop.
All six meaning-decided duels across the three comparisons go to her,
at 2/3/1 of 12 per pairing at the operating margin.
Those counts are small by design of the stage; at margin $0.05$ she
takes 11 of 14.
The instrument raises exactly two flags against her.
One is a hallucination flag on a deliberate referral concretisation
(``psychologische Beratungsstelle, Hausärztin/Hausarzt''), a benign
and professionally licensed addition; two comparable additions in
other items pass the confirmer.
The other is a missing-message verdict, and it is an extraction
artefact: the extractor turned the source's closing question into an
advice statement, while her translation keeps the question.
On the simplicity side none of the 12 texts passes the calibrated
critic thresholds: mean sentence length runs 9.4–15.0 words against
the calibrated ${\leq}8.6$, and the Wiener Sachtextformel sits above
the ${\leq}5.0$ target in 10 of 12.
The aggregate duels therefore go 9:3 (medium), 9:3 (loop) and 10:2
(student) against her, entirely through the simplicity stage.
The expert translator settles the trade-off between simplification
and preservation toward explanation and length, and a criterion
calibrated on student-rated model outputs votes her translations
down.
Caveats: one translator, 12 items, no client context, and her
comments also note that vagueness in the source carries over into
Easy Language.

\paragraph{Blind human studies (details).}
Four blind pairwise studies share the stratified 30-item subset
(identical-pair controls, layout-normalised, no tie option in the
interface): the loop vs.\ Medium pair (C), the two pairs within
the actor's style
(A: loop vs.\ seeded zero-shot; B: loop vs.\ rewrite control), and
the Arm-2 pair (D: Ministral-3B vs.\ Medium).
All four pose the judge-v1 question: which simplification follows the
16 rules better?
They also carry the judge prompt's trailing meaning note verbatim
(no omissions, no additions, meaning preserved), so they do not
presuppose the meaning-first ordering.
C (two raters): the aggregate verdict holds in either presentation
slot, at 74\% versus 73\% for the medium texts, even though the
randomisation put medium first 19 times and second 11 times; the
per-rater aggregates are 23:7 and 21:9.
The 60 votes are not independent, because both raters judged the
same 30 texts.
We therefore test by text: on 15 texts both raters chose Medium, on
one text both chose the loop, and on 14 they disagreed (sign test
over the 16 unanimous texts, $p{=}.0005$).
Item-level agreement is at chance ($\kappa{=}-0.19$), and since all
four identical-pair controls drew forced votes, the interface causes
part of that item-level noise.
A and B (three raters each, complete) did not settle, at 48:33 and
48:41, and the raters point in different directions: per-rater 14:14,
19:8 and 15:11 (A); 14:16, 19:11 and 15:14 (B).
Debriefing points to criterion weighting rather than noise alone: one
rater reported judging mainly by the
plain-language rules with a preference for shorter texts, while
another documented a directional expectation about the loop's meaning
loss during labelling.
The split that separates the two instruments thus also separates the
raters, which is why we report per-rater splits throughout.
D (three raters, complete): 34:55 for the teacher overall, per-rater
6:23, 13:17 and 15:15, with the rules-first rater at parity and the
meaning-sceptical rater the most pro-teacher.

\subsection{Distill}

\paragraph{Training.}
We train with QLoRA at $r{=}16$ and $\alpha{=}32$, using NF4 double
quantisation, a learning rate of $2{\cdot}10^{-4}$, 2 epochs and bf16
compute.
SFT runs on 5{,}303 pairs and takes 1.8h on one A100.
DPO runs at $\beta{=}0.1$ for 1 epoch and takes 38\,min on 1{,}689
judge-verified pairs, reaching a final preference accuracy of
$0.78$.
Those pairs come from 2{,}453 first-draft-vs.-final candidates, and
the filter drops revisions that regressed.
The DPO variant adds nothing over SFT (Table~\ref{tab:distill}).
All of these are standard QLoRA and DPO settings, which we adopted as
they are without sweeping a single training hyperparameter; the only
calibrated quantities in the pipeline are the four critic thresholds,
fixed on the validation split by the 90th-percentile rule above.
Arm-2 training uses the same hyperparameters on 5{,}303
medium-teacher SFT pairs and 5{,}303 DPO pairs, where the chosen side
is the teacher output and the rejected side the production model's
first draft, unverified by design.
Because the Qwen3.5 and Ministral-3 students are multimodal wrappers,
we load them through their image-text classes and restrict LoRA to
the language model with regex-scoped target modules, training them
under a preemptible queue with step-50 checkpointing and automatic
resume.

\paragraph{Arm-1 duel details.}
Table~\ref{tab:distill} holds all Arm-1 duels on EVAL-100, under the
validated judge with three-pass majority; the main text discusses
them.
Against the 24B teacher the SFT student's deficit is not significant
(42\%, exact binomial $p{=}.13$), yet equivalence still fails under
two one-sided tests, even at $\pm$15pp ($p{=}.088$; $\pm$10pp:
$p{=}.38$).
An earlier single-pass run read 6pp higher, which is the judge-noise
band that motivated the majority protocol.
The independent Llama-3.3-70B judge prefers the teacher in
both-orders duels: the student wins 18/78 decided duels, CI
$[14,33]$, with only 22\% ties and no length preference in this
pairing (45/78).
The low tie rate indicates a perceptible quality gap, and it fits the
finding that candidate quality distance modulates
position bias~\citep{Shi2025}.

\begin{table}[t]
\centering
\small
\begin{tabular}{lcc}
\toprule
\textbf{Duel (student vs.\ baseline)} & \textbf{Win} & \textbf{95\% CI} \\
\midrule
zero-shot 4B vs.\ zero-shot 24B & 18\% & $[11, 26]$ \\
SFT-4B vs.\ zero-shot 4B & 75\% & $[66, 83]$ \\
SFT-4B vs.\ zero-shot 24B & 42\% & $[33, 52]$ \\
SFT-4B vs.\ SFT-4B on first drafts & 65\% & $[56, 74]$ \\
DPO-4B vs.\ zero-shot 24B & 31\% & $[22, 40]$ \\
DPO-4B vs.\ critic loop & 31\% & $[22, 40]$ \\
\bottomrule
\end{tabular}
\caption{Arm-1 distillation duels on EVAL-100 (validated judge,
three-pass majority). Loop-refined targets beat first-draft targets;
equivalence to the 24B model is not established; DPO adds nothing.}
\label{tab:distill}
\end{table}

\paragraph{Arm-1 meaning-first measurement (post-hoc).}
This is the Arm-1 SFT student against its zero-shot 24B teacher on
EVAL-100, under the meaning-first protocol.
The aggregate is 46:54 at margin $0.10$, 41:59 at $0.05$ and 46:54 at
$0.15$, and the meaning stage decides 40 duels almost evenly
($19{:}21$).
Coverage is $0.900$ against $0.909$ (paired difference $-0.009$, 95\%
CI $[-0.036, 0.017]$; TOST-equivalent at $\pm 5$pp, $p{=}0.0014$).
Lost-or-weakened core messages run 88 against 81 of 595, and
hallucination flags 26 against 14.
Now read this against Arm~2, where the student reaches $0.952$ and
the medium teacher $0.949$ on the same core messages.
Both sides of the Arm-1 chain sit about $5$pp lower.
The student inherits the meaning level of its supervision, which is
the mechanism behind the two-arm contrast.

\paragraph{The student trained on first drafts (after review).}
We also scored the ablation student whose targets are the unrefined
first drafts under the meaning stage.
Llama-3.3-70B was no longer available at the original provider, so we
hosted an FP8 version ourselves.
This version is stricter: it counts 10 to 15 more lost or weakened
messages per system and is more lenient on no text.
We therefore re-scored all four systems in the same run, and the
numbers below should be compared only with each other.
Of the 595 core messages, the first-draft student loses or weakens
110 (coverage $0.881$) and the first drafts themselves 91 ($0.901$).
The difference is not significant (paired Wilcoxon, $p{=}.07$).
The loop-trained student and the loop both lose 103 ($0.889$ and
$0.887$, $p{=}.85$).
The two students do not differ significantly (110 against 103,
$p{=}.34$).
The meaning stage therefore shows no advantage of loop-refined
targets over first-draft targets, unlike judge v1 in
Table~\ref{tab:distill}.
Each student stays close to the meaning level of its targets.
The students add more hallucination flags than their targets (37
against 16, and 30 against 18).
The stricter version also confirms the seeded result: the loop loses
or weakens 12 more messages than its drafts ($p{=}.03$).

\paragraph{Arm-2 meaning-first duels on EVAL-100 (margin $0.10$).}
Against the zero-shot medium teacher, Ministral-3-3B loses the
aggregate 35:65 but splits its meaning stage evenly at $9{:}9$, and
its coverage of $0.952$ against the teacher's $0.949$ is
TOST-equivalent at $\pm 5$pp.
Qwen3-4B loses 30:70 with the meaning stage at $11{:}8$, and it too
is TOST-equivalent, at coverage $0.955$ against $0.949$ and a paired
difference of ${+}0.006$ (95\% CI $[-0.012,{+}0.023]$).
Qwen3.5-2B does not reach equivalence: it loses 19:81, its meaning stage
goes $4{:}44$ against it, its coverage drops to $0.833$ against
$0.949$, it raises 59 hallucination flags against the teacher's 10,
and equivalence fails.
Head to head, Qwen3-4B and Ministral-3-3B are meaning-indistinguishable:
the aggregate is 51:49, the meaning stage $7{:}7$, and coverage
$0.955$ against $0.953$ is again TOST-equivalent.
Ministral-3-3B's aggregate edge over the teacher therefore sits
entirely in the simplicity stage, where it scores 26:56 against
Qwen3-4B's 19:62.
Qwen3.5-2B also loses to Ministral-3-3B, 38:62 with the meaning stage
at $6{:}41$, which replicates its deficit against the teacher.

\paragraph{Arm-2 students on REPL-100 and NATIVE-50 (post-hoc).}
Because we chose the headline student on EVAL-100, we re-measured
both 3--4B students against the zero-shot medium teacher on the
held-out splits.
Meaning parity replicates on all four student--split pairs.
Ministral-3-3B reaches coverage $0.954$ against the teacher's $0.945$
on REPL-100 and $0.965$ against $0.959$ on NATIVE-50, while Qwen3-4B
reaches $0.943$ against $0.945$ and $0.966$ against $0.959$.
Each of these four pairs is TOST-equivalent at $\pm 5$pp
($p{\leq}5{\times}10^{-5}$), and the meaning stage decides few duels
and splits them near-evenly, at $10{:}7$ and $7{:}11$ on REPL and
$4{:}3$ and $3{:}3$ on NATIVE.
The teacher's aggregate edge stays confined to the simplicity stage
and widens on the simpler native texts: at margin $0.10$ Ministral
wins $38/100$ on REPL and $13/50$ on NATIVE, Qwen $27/100$ and
$15/50$.
Hallucination flags stay low throughout, at ${\leq}9$ per 50 items,
except for Qwen3-4B on REPL-100 with 16 against the teacher's 5.

\paragraph{Arm-2 student robustness on EVAL-100.}
Ministral-3-3B produces 100 of 100 clean outputs, with no decoder
fallback and no reasoning-trace leaks, and the medium-taught
Qwen3-4B is likewise clean on 100 of 100.
Qwen3.5-0.8B needs 1 fallback and produces 1 leak, which the guard
removes.
Qwen3.5-2B needs 28 fallbacks and emits reasoning traces 33 times
despite the guard,
including two rule-recitation failures.
We keep these outputs unrepaired in the released data so that the
comparisons reflect real student behaviour, and we regenerated only
the token-budget truncation artefacts, at a larger budget.

\subsection{All duels in one table}

\paragraph{Full duel matrix.}
Table~\ref{tab:matrix} collects every duel across instruments and
splits in one place, in the main text's wins:losses convention.

\begin{table}[t]
\centering
\footnotesize
\setlength{\tabcolsep}{2.6pt}
\begin{tabular}{@{}>{\raggedright\arraybackslash}p{0.44\columnwidth}@{}
                r@{}l@{\hspace{4pt}} c c c@{}}
\toprule
 & \multicolumn{2}{c}{\textbf{v1}} & \textbf{v2-m} & \textbf{v2-a} & \textbf{HU} \\
\midrule
\multicolumn{6}{@{}l}{\emph{Shared writing style (all Mistral-Small-3.2)}}\\
loop vs.\ zero-shot, seeded & 38:14\, & \ci{62}{85} & 3:6 & $^{\ddagger}$ & 48:33 \\
rewrite ctrl.\ vs.\ zero-shot & 77:23\, & \ci{68}{85} & --- & --- & --- \\
loop vs.\ rewrite control & 42:58\, & \ci{33}{52} & 8:8 & 41:59 & 48:41 \\
\addlinespace[2pt]
\multicolumn{6}{@{}l}{\emph{loop vs.\ Medium, by split}}\\
EVAL-100 & 79:21\, & \ci{71}{87} & 2:22 & 62:38 & 16:44 \\
REPL-100 & 79:21\, & \ci{71}{87} & 7:21 & 64:36 & --- \\
MID-100 & 78:22\, & \ci{70}{86} & 6:11 & 71:29 & --- \\
NATIVE-50 & 37:13\, & \ci{62}{86} & 3:8 & 30:20 & --- \\
\addlinespace[2pt]
\multicolumn{6}{@{}l}{\emph{Distillation, Arm 1}}\\
SFT student vs.\ untuned & 75:25\, & \ci{66}{83} & --- & --- & --- \\
SFT student vs.\ 24B teacher & 42:58\, & \ci{33}{52} & 19:21 & 46:54 & --- \\
\addlinespace[2pt]
\multicolumn{6}{@{}l}{\emph{Arm-2 students vs.\ Medium}}\\
Ministral-3B, EVAL & \multicolumn{2}{c}{---} & 9:9 & 35:65 & 34:55 \\
Ministral-3B, REPL & \multicolumn{2}{c}{---} & 10:7 & 38:62 & --- \\
Ministral-3B, NATIVE & \multicolumn{2}{c}{---} & 4:3 & 13:37 & --- \\
Qwen3-4B, EVAL & \multicolumn{2}{c}{---} & 11:8 & 30:70 & --- \\
Qwen3.5-2B, EVAL & \multicolumn{2}{c}{---} & 4:44 & 19:81 & --- \\
\addlinespace[2pt]
\multicolumn{6}{@{}l}{\emph{Human expert, 12 items}}\\
expert vs.\ Medium & \multicolumn{2}{c}{---} & 2:0 & 3:9 & --- \\
expert vs.\ loop & \multicolumn{2}{c}{---} & 3:0 & 3:9 & --- \\
expert vs.\ Ministral-3B & \multicolumn{2}{c}{---} & 1:0 & 2:10 & --- \\
\bottomrule
\end{tabular}
\caption{All duels as wins:losses over decided duels, first-named
system first. Every judge-v2 cell uses the $0.10$ operating margin;
the protocol paragraph above holds the sweeps. v1 = three-pass
majority with 95\% bootstrap CIs on the share; v2-m/v2-a = judge v2
meaning stage/aggregate; HU = blind human studies (details above).
$^{\ddagger}$Carries no information: 48 unchanged drafts fall through
to form-stage coin flips (protocol paragraph).}
\label{tab:matrix}
\end{table}

\subsection{Discussion, deployment and release}

\paragraph{Counselling-specific error classes (sketch).}
Three further classes join the three failure modes that motivate the
paper.
(4)~\emph{Modality shifts}: an ability or a possibility comes out as
a fact or a duration.
(5)~\emph{Attribution and register errors}: the client's
self-description turns into a counsellor judgement.
(6)~\emph{Loss of therapeutic validation}: the recommendations
remain while the relationship moves are lost.
Additions fall into three severity tiers, from an invention (an
unsupported clinical claim) through modality-weakening speculation
down to benign exemplification, that is, worked example sentences
that spell out an abstraction the source licenses.
That mildest tier is a legitimate plain-language technique, and
word-level counting misreads it as an addition.

\paragraph{Safety-statement audit.}
We labelled 107 safety-relevant statements across the benchmark's
crisis-adjacent items, in six categories: counselling boundaries (81
statements), addiction risk (15), violence and abuse (5), emergency
contacts (3), crisis (2) and medical warnings (1).
Every simplification then goes through the same three-way
confirmation protocol, which yields a loss rate per category.
The acute categories are almost absent from the translated benchmark:
among its 200 items, one carries a crisis statement and none carries
an emergency contact.
All three emergency-contact statements and one of the two crisis
statements occur in NATIVE-50, which also carries suicide-related
content, police referrals and hotline numbers, and that is what
motivates the natively German subset.
After manual review, 98 of the 107 statements remain.
We compare the systems under a three-pass protocol on EVAL-100,
REPL-100 and NATIVE-50: GPT-OSS-120B judges each statement three
times as kept, weakened or omitted, and the median decides.
The three passes agree on 88\% of the 294 judgements.
The loop loses or weakens 30 of the 98 statements (31\%, 95\% CI
21--40), Medium 20 (20\%, CI 12--29) and the Ministral-3B student 21
(21\%, CI 13--30).
Paired over the statements, the loop loses 15 that Medium keeps, and
Medium loses 5 that the loop keeps (exact McNemar $p{=}.041$).
The student does not differ from Medium (11 against 10).
Almost all losses are weakened statements, and most of them are
referrals to professional help (26, 17 and 15 of 76).
The ten statements in the acute categories are too few for rates, so
we read each of them.
No system omits an emergency contact, but the student weakens one of
the three.
The loop weakens one of the two crisis statements: an instruction not
to self-harm becomes a description (``you do not want to hurt
yourself'').
All three systems lose one warning about a cycle of abuse, where
``abuse and reconciliation'' becomes ``arguments and
reconciliation''.

\paragraph{Deployment status and footprint.}
Simplification runs in the application's live chat, on demand and per
message.
So far it runs in a test counselling centre with the practice
partners, not yet with real clients, and target-group evaluations are
scheduled before any client use.
The loop costs more per message than a single zero-shot call, and
in return it records the per-draft thresholds and the entailment
check (call counts above).
The distilled 3B student removes even that cost, since it runs on one
commodity GPU on-premise with no per-call cost and no third-party
data transfer, and its remaining deficit lies in the simplicity stage
alone, where a light post-edit or the loop's rule critic can help.
Weight-only quantisation shrinks the footprint further without
touching meaning.
Converted to a $2.0$~GB GGUF file (llama.cpp \texttt{Q4\_K\_M}), the
primary student is indistinguishable from its bf16 original on
EVAL-100 under judge v2: it takes 56:44 over 100 duels at coverage
$0.949$ against $0.953$ and 15 hallucination flags against 10, and 86
of the 100 duels are decided in the simplicity stage alone.
We read all 11 flagged sentences against their sources: four are
genuine meaning errors (one invents examples, three reverse the
source's intent), three are gate false alarms, and four are mild
drifts --- an overstatement and a comparison turned into an equation,
twice next to a grammatical slip.
The annotated review ships with the release.
Since the bf16 original derails on one of the same items,
quantisation alone does not cause these errors.

\paragraph{Criterion-audit checklist (domain-agnostic).}
The practical recommendations of the main paper in full; each step
names the instrument this paper uses to implement it.
(1)~\emph{Judge robustness}: per-judge swap audit in both presentation
orders; report flip and deadlock rates.
(2)~\emph{Endpoint stability}: re-issue byte-identical queries; if
verdicts flip, adopt a $k$-pass majority protocol.
(3)~\emph{Self-preference}: keep the judge out of the generator pool
or verify candidate provenance; route own-output duels to an
uninvolved judge.
(4)~\emph{Criterion inventory}: enumerate what the criterion's rules
actually weight; name the dimensions it does not represent.
(5)~\emph{Self-justifications}: elicit rationales on unanimous duels;
count citations per quality dimension.
(6)~\emph{Dose--response}: regress verdicts on a surface proxy the
criterion might reward (here: sentence-length gap).
(7)~\emph{Format ablation}: re-present identical content in different
layouts to bound pure format confounds.
(8)~\emph{Missing-dimension instrument}: score the unrepresented
dimension with disjoint models, ordered lexicographically by which
failure the reader can recover from; report margin sensitivity.
(9)~\emph{Controls}: seed duels on identical drafts and run a generic
rewrite control before crediting any critique architecture.

\paragraph{Release manifest.}
We release the pipeline and evaluation code as all numbered scripts.
The release also holds every prompt, including the German 16-rule
prompt in the reworded version described above.
It carries the aggregated human judgements per candidate, the
calibrated thresholds and seeds, and the duel and three-pass
protocols.
It carries the safety-audit labels (107 statements with categories),
the error-taxonomy sketch, and the 12 expert reference translations
with their variants and translator comments.
Finally it holds the unrepaired student outputs behind every reported
comparison.
The repository also holds the anonymised rater-level judgements
behind the reported analyses
(\url{https://github.com/th-nuernberg/meaning-first-simplification}).
The student adapters (QLoRA weights) will be released on Hugging Face
(\url{https://huggingface.co/th-nuernberg}).
The translated benchmark texts come from public research datasets by
machine translation, so redistribution follows the source licences.
We release the corpus-construction scripts, and anyone can rebuild
the benchmark from the originals with them.
NATIVE-50 comes from project-internal simulated counselling.
It is available on request under a research agreement.

\end{document}